\documentclass[10pt,twocolumn,letterpaper]{article}

\usepackage[pagenumbers]{cvpr} % arXiv version

\usepackage{cuted} %< for strip environment

\usepackage{currfile} %< for \currfilebase macro

\usepackage{caption} %< for "\captionof" commands (teaser)
\usepackage{booktabs}
\usepackage{multirow}
\usepackage{tikz}
\usetikzlibrary{arrows.meta,positioning,fit,calc}
\usepackage{xspace}
\usepackage{amsmath,amssymb}

\usepackage{xr}
\usepackage{pgfplots} \pgfplotsset{compat=1.18}
\definecolor{cvprblue}{rgb}{0.21,0.49,0.74}
\newcommand{\sd}[1]{{\scriptsize$\pm$#1}}
\usepackage[pagebackref,breaklinks,colorlinks,allcolors=cvprblue]{hyperref}
\usepackage{mathtools}
\mathtoolsset{showonlyrefs=true}
\def\confName{CVPR}
\def\confYear{2027}

\title{Efficient Latent Planning with Pretrained Encoders}

\author{
Yuchen Fang$^{1}$\thanks{Corresponding author. Email: \texttt{yc\_fang@berkeley.edu}}, Roger Hsiao$^{2}$, James Demmel$^{1}$, Javad Lavaei$^{1}$\\
$^{1}$University of California, Berkeley \quad $^{2}$NVIDIA
}

\begin{document}

\maketitle

\begin{abstract}
World models built on frozen visual encoders typically propagate dense patch features through imagined trajectories, creating a major computational bottleneck during action search. We introduce \textbf{Frozen Eyes}, a framework that compresses these frozen visual features into a single 192-dimensional state for fast latent planning. By jointly training a task-specific adapter and an action-conditioned predictor on reward-free interaction data—while leaving the visual backbone entirely frozen—we demonstrate that effective planning does not actually require dense spatial patches.
Across four benchmark tasks, the method proves highly efficient. On Push-T, Frozen Eyes (using DINOv2 ViT-S) achieves a 90.0\% success rate, outperforming DINO-WM by 16.5 percentage points and approaching the success rate of LeWM. It matches LeWM's sub-second planning latency (0.63s), running roughly $200\times$ faster than DINO-WM. Downstream training, including offline feature extraction, takes only 1.8 hours, compared to 9.4 hours for LeWM and over 30 hours for DINO-WM.
The framework also scales well to long-horizon navigation; on Two-Room distant goals, compact V-JEPA~2 states reach 67.7\% success, beating LeWM by nearly 50 percentage points. While heavily compressed states still struggle with precise spatial tasks like Cube manipulation, our diagnostics show that selecting the right adapter architecture and applying offline color augmentation significantly improves visual robustness and narrows the accuracy gap. Ultimately, these results establish compact frozen-feature states as a highly efficient and competitive alternative to dense patch rollouts.
\end{abstract}

\section{Introduction}
\label{sec:intro}

\begin{figure}[!t]
  \centering
  \includegraphics[width=\columnwidth]
    {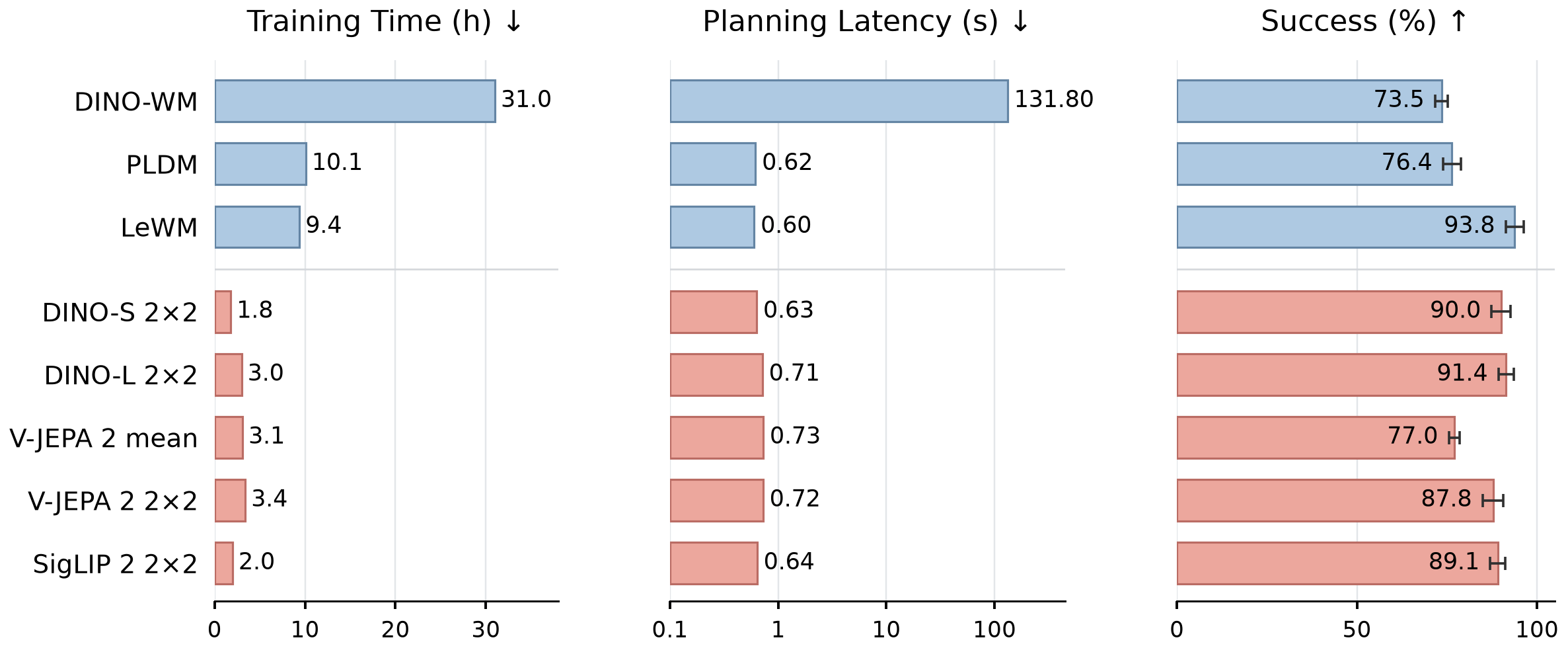}
  \caption{\textbf{Competitive planning with lower downstream cost on Push-T.}
Training time
and planning latency include image encoding.
Blue denotes baselines; coral denotes Frozen Eyes.
Latency uses a logarithmic axis; error bars show standard deviations.}
  \label{fig:cost-success}
\end{figure}

\begin{figure*}[!t]
    \centering
    \includegraphics[width=\linewidth]{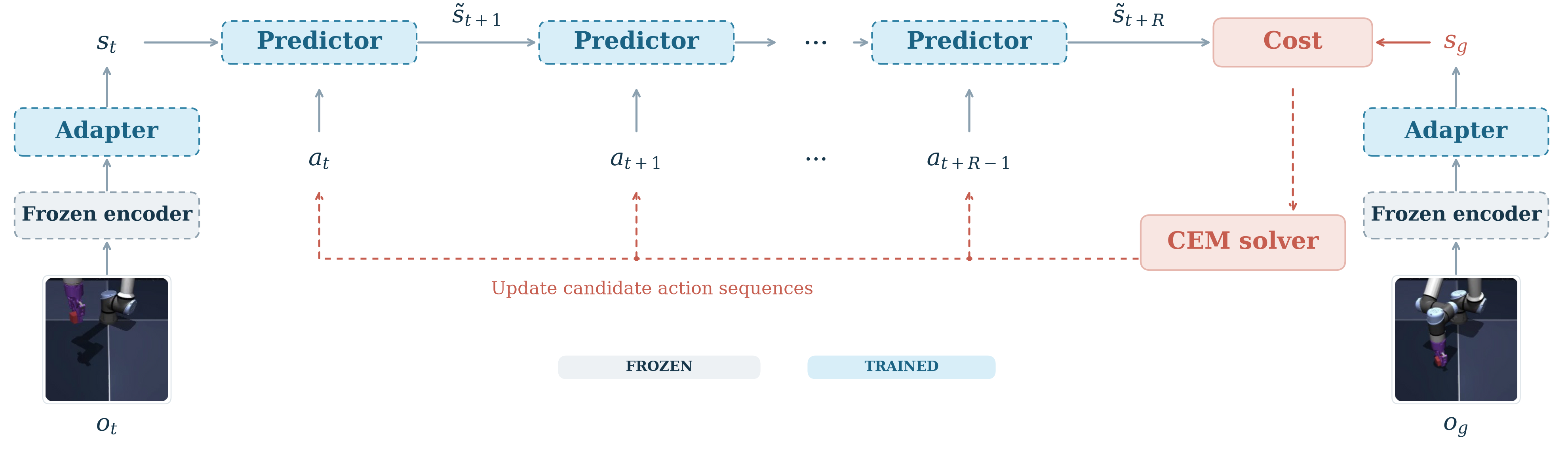}
    \caption{\textbf{Goal-conditioned latent planning at test time.} The current observation $o_t$ and goal image $o_g$ are encoded and adapted once per planning call into compact 192-dimensional states $s_t$ and $s_g$. The cross-entropy method (CEM) solver iteratively updates candidate action sequences $a_{t:t+R-1}$ by rolling out the predictor autoregressively to minimize $\|\tilde{s}_{t+R} - s_g\|_2^2$.}
    \label{fig:planning}
\end{figure*}

Visual world models enable planning by predicting the
consequences of candidate actions.
In reward-free, goal-conditioned planning, the model
represents observations and goal images in a latent space,
and the planner searches for actions whose predicted
outcome approaches the goal.
Because action search repeatedly evaluates imagined
trajectories, the representation propagated through these
rollouts directly affects planning cost.
We ask: \emph{can a frozen pretrained visual encoder
support fast, accurate planning without propagating
a dense spatial state?}

DINO-WM~\cite{zhou2025dinowm},
V-JEPA~2-AC~\cite{assran2025vjepa2},
JEPA-WM~\cite{terver2025jepawm}, and
ALPS~\cite{liu2026alps} learn dynamics over spatial
features from frozen encoders.
These representations preserve visual detail, but
propagating hundreds of tokens per observation makes
repeated prediction expensive.
PLDM~\cite{sobal2025pldm} and
LeWM~\cite{maes2026lewm} instead learn compact
representations directly from pixels.
LeWM represents each observation as a single
192-dimensional state, enabling subsecond planning, but
trains its visual encoder jointly with the
predictor for each environment.
Thus, we wonder if combining a pretrained encoder with compact
dynamics could retain fast planning
while reducing downstream training workload.

Existing evidence leaves the feasibility of this
combination unresolved.
In DINO-WM, replacing DINOv2's patch features with its
\texttt{[CLS]} token reduces Push-T success to 44.0\%~\cite{zhou2025dinowm}.
This finding shows that a global token is insufficient
under that model configuration; but it does not establish that dense patch features are necessary for planning.
The readout, its adaptation to the task, and the
prediction objective may all affect the outcome.
Recent approaches reduce the number of spatial
tokens~\cite{xu2026costgrad,chun2026sparseimagination}
or compress frozen features into short discrete
sequences~\cite{kim2026compact}.
Concurrent work uses pretrained features to supervise
a visual encoder trained from
pixels~\cite{wang2026anchorwm}. In a complementary approach, we  study a single continuous planning state learned
directly from a fixed readout of a frozen encoder.

\begin{figure*}[!t]
\centering
    \includegraphics[width=\linewidth]{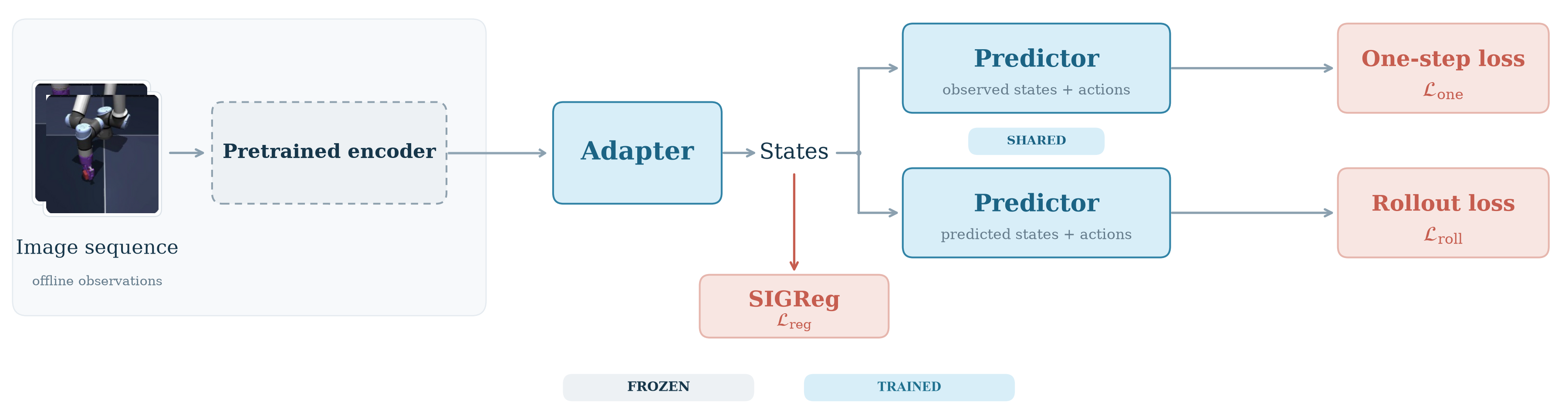}
    \caption{\textbf{Frozen Eyes training pipeline.} Offline image observations pass through a frozen pretrained visual encoder. A learned adapter maps frozen visual features into
192-dimensional states.
The adapter and shared predictor are trained jointly
with one-step prediction ($\mathcal{L}_{\text{one}}$), autoregressive rollout
supervision ($\mathcal{L}_{\text{roll}}$), and SIGReg ($\mathcal{L}_{\text{reg}}$) regularization. }
\label{fig:training_pipeline}
\end{figure*}

We introduce \emph{Frozen Eyes}, which maps a summary
token, patch mean, or coarse spatial grid into a
192-dimensional state through a learned adapter
(\cref{fig:training_pipeline}).
Building on LeWM's transformer predictor and CEM
planning procedure, we jointly train the adapter
and an action-conditioned predictor using one-step
prediction, autoregressive rollout supervision, and
SIGReg~\cite{balestriero2025lejepa} anti-collapse
regularization.
The adapter and predictor are trained separately for
each environment, while the visual encoder remains
frozen.
During planning, the encoder processes the current
frame and goal image once; candidate rollouts then
operate entirely on compact states.

We evaluate Frozen Eyes across four benchmarks: Push-T, Two-Room, Cube, and Reacher, using several pretrained encoders. On Push-T, DINOv2 ViT-S with a $2\times2$ grid readout achieves a 90.0\% success rate, outperforming DINO-WM by 16.5 percentage points and approaching LeWM. It matches LeWM's sub-second planning latency (0.63\,s), planning roughly $200\times$ faster than DINO-WM. Downstream training, including offline feature extraction, takes 1.8 hours, compared with 9.4 hours for LeWM and over 30 hours for DINO-WM. Compact states also support long-horizon navigation: on distant Two-Room goals, V-JEPA~2 reaches 67.7\% success, approaching DINO-WM and beating LeWM by nearly 50 percentage points.

Our analysis shows that how features are read out and adapted matters as much as the choice of frozen encoder. On Push-T, coarse spatial readouts outperform global pooling even when adapter parameter counts are matched. Nonlinear adaptation works better for manipulation, whereas linear adaptation improves Two-Room navigation. Prediction accuracy alone does not explain this reversal: the adapted state must also provide useful distances to the goal. Rollout supervision likewise behaves differently across model recipes, improving Frozen Eyes while hurting LeWM in the tested configuration.

These gains come with clear limitations. Cube manipulation remains below DINO-WM, though a diagnostic planning cost that emphasizes cube placement narrows the gap. Like LeWM, Frozen Eyes is sensitive to color changes. Training with color augmentation substantially improves its robustness, yielding slightly higher mean success than DINO-WM on held-out colors, while providing little benefit to LeWM under the same training recipe. Together, these results establish compact frozen-feature states as a practical alternative to dense patch rollouts and identify where further improvements are needed.

Our contributions are:
\begin{enumerate}
    \item We show that frozen pretrained encoders can support effective planning through a single 192-dimensional state, enabling sub-second action search without dense patch features.
    \item We isolate the roles of spatial readouts, linear versus nonlinear adaptation, and rollout supervision, showing how they balance dynamics accuracy against goal-distance alignment.
    \item We benchmark planning success, latency, downstream training cost, and color robustness, clarifying both the practical gains and remaining limitations of compact frozen-state planning.
\end{enumerate}

\section{Related work}
\label{sec:related}

\paragraph{Compact latent world models.}
PLDM~\cite{sobal2025pldm} and LeWM~\cite{maes2026lewm} learn compact world models from reward-free offline interaction data, jointly training visual encoders and dynamics predictors with VICReg-style~\cite{bardes2022vicreg} and SIGReg~\cite{balestriero2025lejepa} regularization, respectively. LeWM represents each observation as a 192-dimensional state and supports approximately one-second planning. Temporal straightening~\cite{wang2026straightening} also learns representations for prediction and planning. We build on LeWM's transformer predictor and planning procedure, replacing its environment-specific visual encoder with a frozen pretrained backbone and a learned adapter. We also use linear predictor projections and add autoregressive rollout supervision.

\vskip0.1cm

\noindent \textbf{Frozen visual representations for planning.}
R3M~\cite{nair2022r3m} and VIP~\cite{ma2023vip} demonstrate the value of pretrained visual representations for robot learning. DINO-WM~\cite{zhou2025dinowm} predicts frozen DINOv2~\cite{oquab2024dinov2} patch features for goal-conditioned planning. Its lower performance with a \texttt{[CLS]} readout motivates examining how readout and adaptation affect compact states. V-JEPA~2-AC~\cite{assran2025vjepa2}, JEPA-WM~\cite{terver2025jepawm}, and ALPS~\cite{liu2026alps} likewise model dynamics using spatial features. Concurrent work, Anchor-WM~\cite{wang2026anchorwm}, transfers pretrained representations to a compact encoder trained from pixels. Frozen Eyes instead retains the pretrained backbone and learns an adapter and predictor directly on its fixed features.

\vskip0.1cm

\noindent \textbf{Efficient planning with pretrained features.}
Sparse Imagination~\cite{chun2026sparseimagination} and CostGrad~\cite{xu2026costgrad} reduce spatial-token computation through random token dropping and cost-based token selection, respectively. CompACT~\cite{kim2026compact} compresses frozen visual features into a short discrete token sequence. We study a single continuous state obtained from a fixed feature readout, focusing on the effects of spatial pooling, adaptation, and training objectives. Faster planning algorithms~\cite{masip2026ffjepa,pham2026leap} address a complementary problem: accelerating search with an already trained world model. Our focus is reducing the representation and training costs of the world model itself.

\section{Method}
\label{sec:method}

\begin{figure*}[t]
    \centering 
    \includegraphics[width=0.23\linewidth]{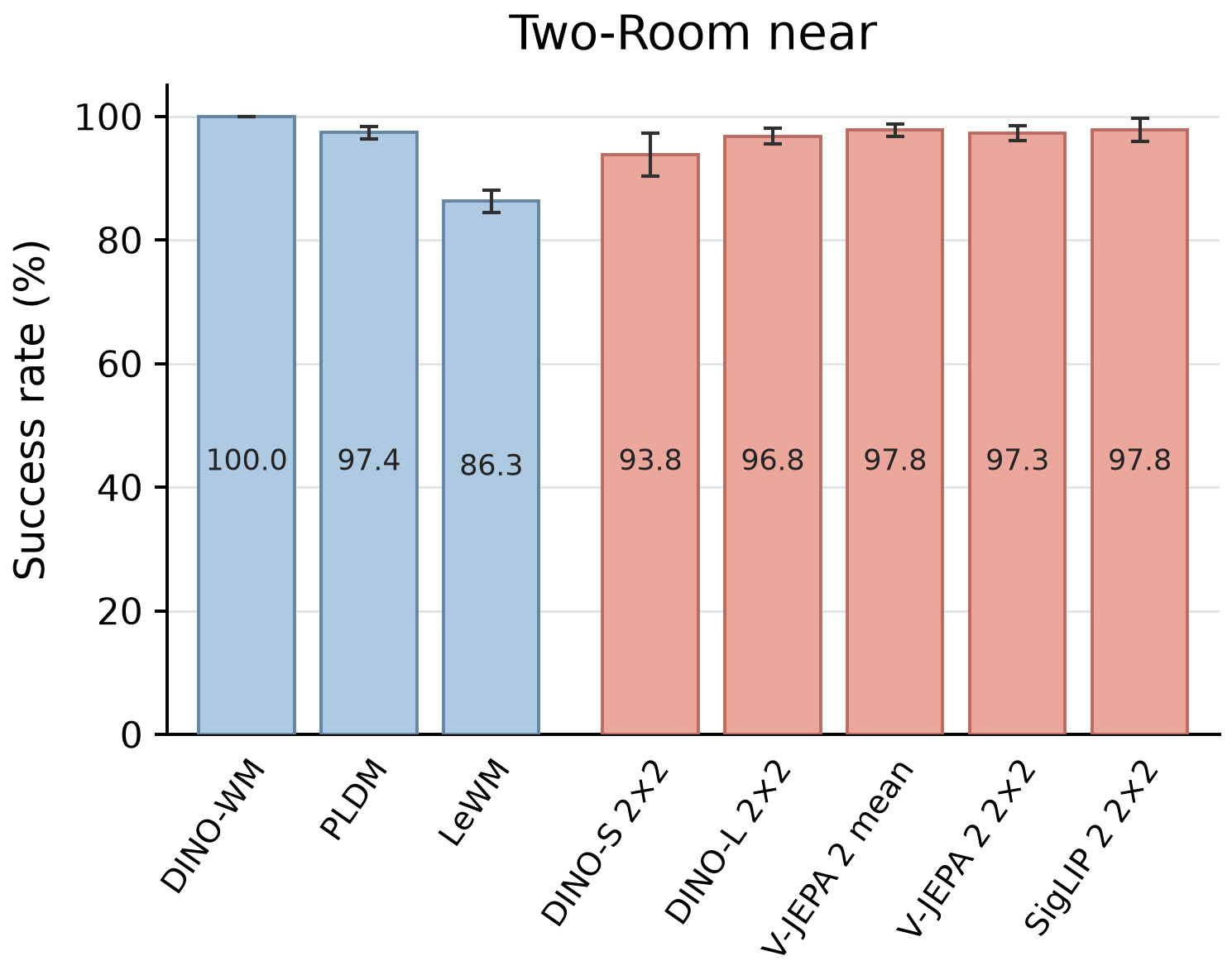} 
    \includegraphics[width=0.23\linewidth]{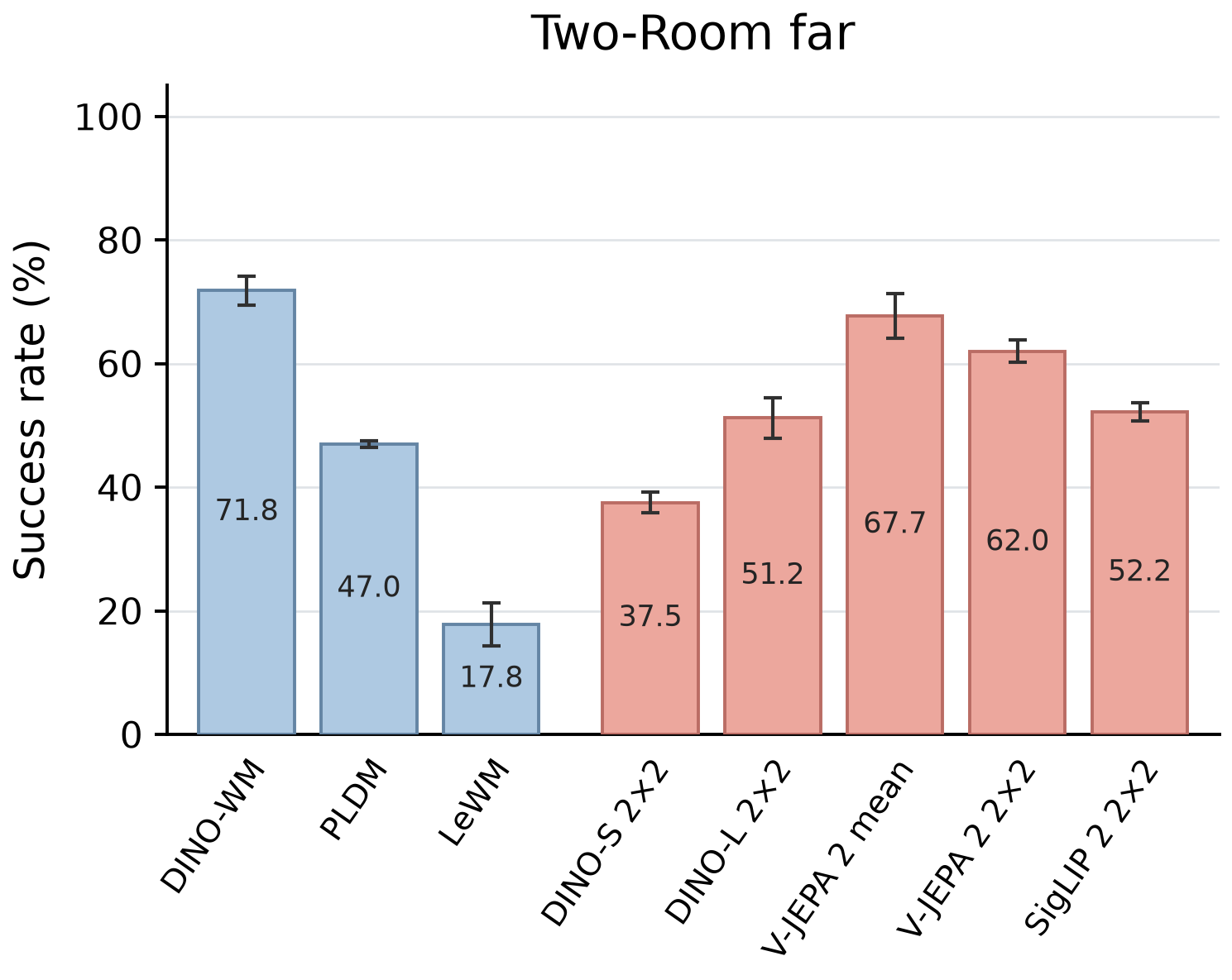}  
    \includegraphics[width=0.23\linewidth]{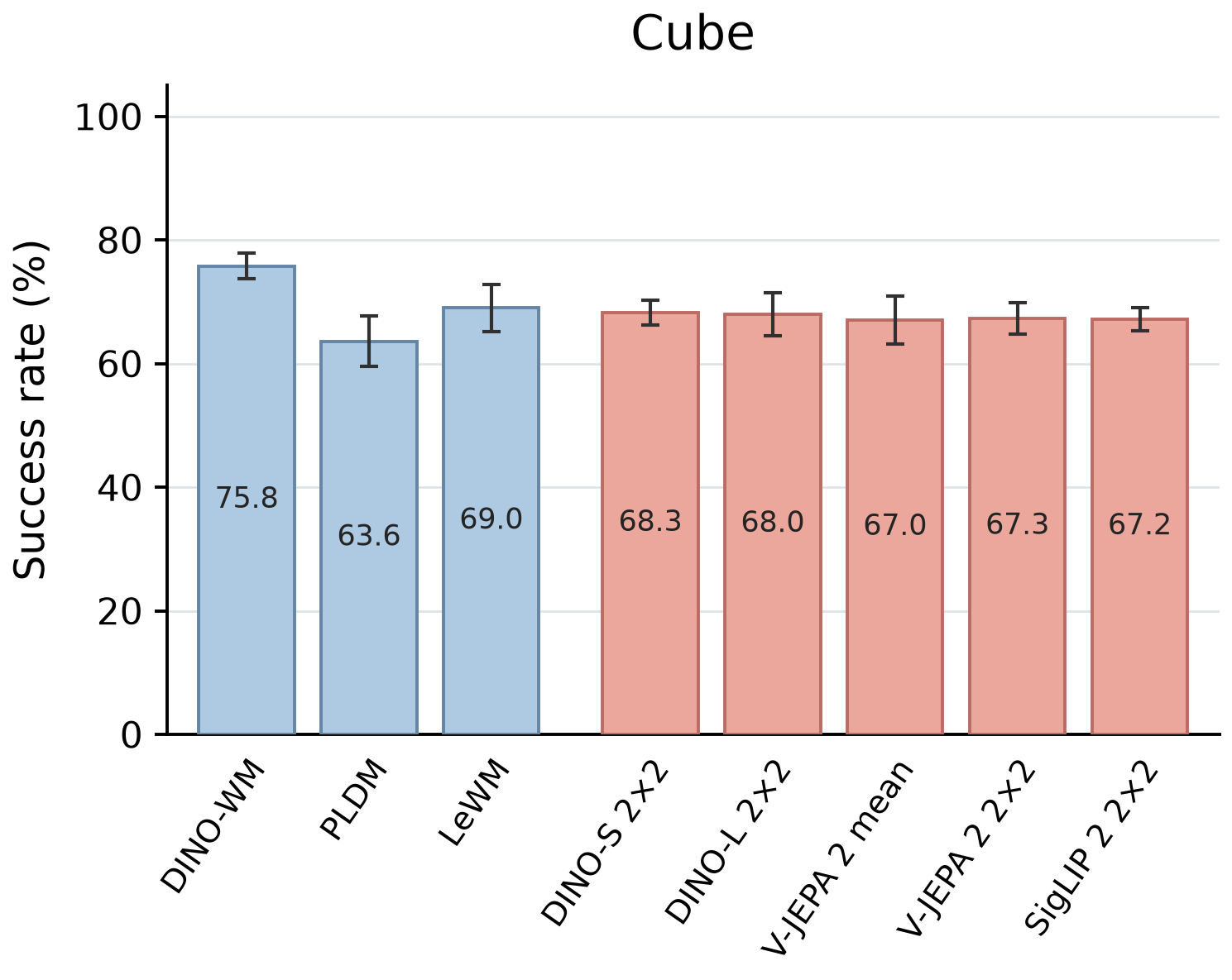} 
    \includegraphics[width=0.23\linewidth]{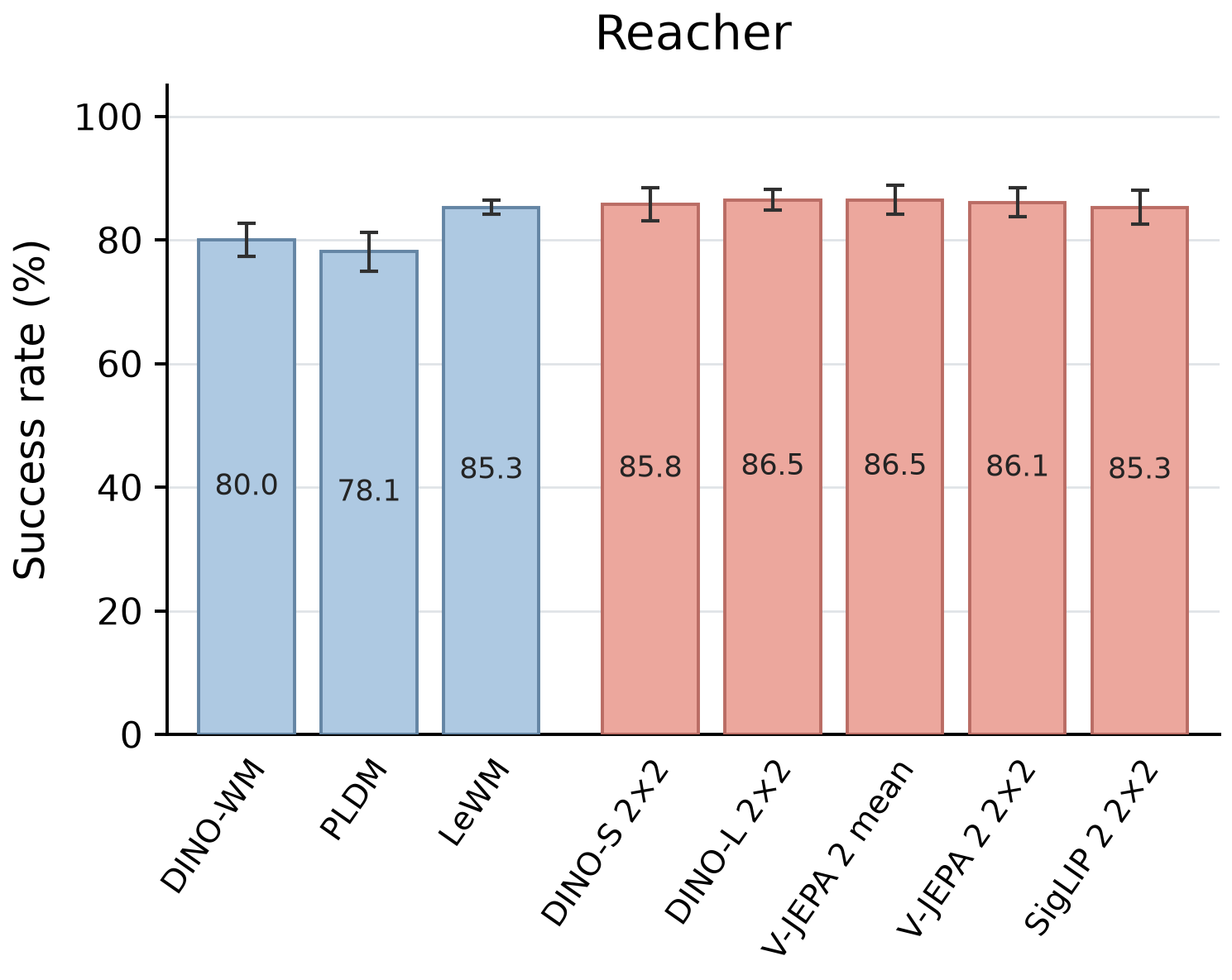} 
    \caption{\textbf{Planning success across environments.}
Success (\%), mean $\pm$ std.
Blue denotes baselines; coral denotes Frozen Eyes.
Frozen Eyes uses linear adapters on Two-Room and Cube,
and nonlinear adapters on Reacher.
Push-T results appear in \cref{fig:cost-success}.}
    \label{fig:main}
\end{figure*}

Frozen Eyes replaces LeWM's
environment-specific visual encoder with a frozen pretrained
encoder and a learned adapter
(Figure \ref{fig:training_pipeline}). We also replace LeWM's
MLP output head with a linear projection, add a linear
input projection, and train with autoregressive rollout
supervision. For each environment, the adapter and predictor
are trained jointly on reward-free offline interaction data.

Let $o_t$ denote an observation and $a_t$ the block of
actions between $o_t$ and $o_{t+1}$.

\subsection{Compact planning states}
\label{sec:state}

A frozen encoder $E$ and fixed readout $r$ produce\vskip-0.3cm
\begin{equation}
    x_t=N\bigl(r(E(o_t))\bigr)\in\mathbb{R}^{m},
    \label{eq:frozen-feature}
\end{equation}
\vskip-0.1cm
\noindent where $N$ denotes the operation that standardizes features using fixed training-set
statistics. Each observation is encoded independently.
For patch-based encoders, $r$ selects a summary token,
averages patches, or pools them into a $g\times g$ spatial
grid. Grid features are concatenated, giving $m=g^2c$
for channel width $c$, following single-level spatial
pyramid pooling~\cite{he2015spp}. Our default grid uses
$g=2$. Other encoders provide register features or pooled
latent maps.

\vskip0.3cm
\noindent \textbf{Learned adaptation.}
\label{sec:adapter}
The adapter maps these features into a compact state:\vskip-0.3cm
\begin{equation}
    s_t=A_\theta(x_t)
       =Wx_t+b+f_\theta(x_t)\in\mathbb{R}^{d},
    \label{eq:adapter}
\end{equation}\vskip-0.2cm
\noindent where $d=192$. We compare an affine adapter, termed
\emph{linear}, with $f_\theta\equiv0$, and a nonlinear
adapter with a residual MLP branch $f_\theta$.
The environment-specific choices and their comparison
are reported in Sections \ref{sec:encoders} and \ref{sec:ablations}.

Because $E$, $r$, and $N$ are fixed, features can be
encoded once and stored. Training then requires only
adapter and predictor evaluations. 

\subsection{Learning compact dynamics}
\label{sec:predictor}

The action-conditioned predictor $F_\phi$ follows LeWM's causal transformer backbone with AdaLN-zero conditioning~\cite{peebles2023dit} and a maximum history of $H=3$ states. Unlike LeWM, which uses no input projection and an MLP output head with BatchNorm, we use simple linear input and output projections, which empirically improves performance.

During training, we sample windows containing six observed states $s_{t:t+R}$ and five action blocks $a_{t:t+R-1}$, where $R=5$ and $v_{i:j}$ denotes the sequence $(v_i,\ldots,v_j)$. The predictor is trained jointly using a one-step loss to learn local dynamics, an autoregressive loss to mitigate compounding errors during planning, and a SIGReg anti-collapse regularizer~\cite{balestriero2025lejepa}. As shown in Section~\ref{sec:ablations}, both rollout supervision and regularization are critical for stable performance.

\vskip 0.3cm
\noindent\textbf{One-step prediction.}
Using observed states as context, the causal predictor outputs
\begin{equation}
    (\hat{s}_{t+1},\ldots,\hat{s}_{t+H}) = F_\phi\bigl(s_{t:t+H-1},a_{t:t+H-1}\bigr).
    \label{eq:teacher-forced}
\end{equation}
Each step relies strictly on the current and preceding ground-truth state--action pairs, providing teacher-forced supervision for the first $H$ transitions.

\vskip 0.3cm
\noindent \textbf{Autoregressive prediction.}
A separate rollout starts from $\tilde{s}_t=s_t$ and recursively predicts
\begin{equation}
    \tilde{s}_{t+k+1} = \left[ F_\phi\bigl( \tilde{s}_{i_{t,k}:t+k}, a_{i_{t,k}:t+k} \bigr) \right]_{\mathrm{last}},
    \label{eq:autoregressive}
\end{equation}
where $i_{t,k}=\max(t,t+k-H+1)$, $k=0,\ldots,R-1$, and $[\cdot]_{\mathrm{last}}$ selects the final output token. Ground-truth actions are used throughout, but \textit{predicted states} are fed back into the model as input. The context window grows to a maximum of $H$ states before sliding forward.

\vskip 0.3cm
\noindent \textbf{Training objective.}
Given the normalized distance metric $\ell(u,v)=d^{-1}\|u-v\|_2^2$, the prediction losses are defined as:
\begin{align}
    \mathcal{L}_{\mathrm{one}} &= \mathbb{E}_{\mathcal{B}} \left[ \frac{1}{H}\sum_{k=0}^{H-1} \ell(\hat{s}_{t+k+1},s_{t+k+1}) \right], \label{eq:one-step-loss} \\
    \mathcal{L}_{\mathrm{roll}} &= \mathbb{E}_{\mathcal{B}} \left[ \frac{1}{R}\sum_{k=0}^{R-1} \ell(\tilde{s}_{t+k+1},s_{t+k+1}) \right], \label{eq:rollout-loss}
\end{align}
where $\mathbb{E}_{\mathcal{B}}$ averages over the sampled minibatch windows. Gradients are retained through the target states and propagate through all autoregressive unrolling steps. 

To prevent the latent representations from collapsing to a constant state, we apply SIGReg~\cite{balestriero2025lejepa} to the observed states at each relative window offset:
\begin{equation}
    \mathcal{L}_{\mathrm{reg}} = \frac{1}{R+1}\sum_{k=0}^{R} \mathrm{SIGReg}(S_k),
    \label{eq:state-regularization}
\end{equation}
where $S_k$ collects the adapter outputs at offset $k$ across the minibatch. SIGReg encourages a Gaussian state distribution via random one-dimensional projections. The total training objective is then
\begin{equation}
    \mathcal{L} = \mathcal{L}_{\mathrm{one}} + \alpha\mathcal{L}_{\mathrm{roll}} + \lambda\mathcal{L}_{\mathrm{reg}},
    \label{eq:loss}
\end{equation}
where we set $\alpha=1$ and $\lambda=0.09$.

\subsection{Goal-conditioned planning}
\label{sec:planning}

At test time, we encode the current observation $o_t$ and goal image $o_g$ into compact states (\cref{fig:planning}):
\begin{equation}
    s_t = A_\theta\bigl(N(r(E(o_t)))\bigr), \qquad s_g = A_\theta\bigl(N(r(E(o_g)))\bigr).
\end{equation}
Given a candidate action sequence $a_{t:t+R-1}=(a_t,\ldots,a_{t+R-1})$, we initialize the rollout with $\tilde{s}_t=s_t$ and apply the trained predictor autoregressively to generate the final predicted state $\tilde{s}_{t+R}$. The planner then minimizes the squared Euclidean distance between this predicted terminal state and the goal state:
\begin{equation}
    J(a_{t:t+R-1};s_t,s_g) = \|\tilde{s}_{t+R}-s_g\|_2^2.
    \label{eq:planning-cost}
\end{equation}
We optimize the action sequences using the cross-entropy method (CEM)~\cite{rubinstein2004cem}. Crucially, the visual encoder and adapter run only once per image; candidate rollouts propagate entirely within the compact latent space, avoiding the computational cost of predicting dense spatial patches.

\section{Experiments}
\label{sec:experiments}

Our experiments examine whether compact states derived from
frozen encoders support effective, efficient planning; how
readout, adaptation, and training choices affect performance;
and how the resulting models respond to changes in visual
appearance.

\subsection{Experiment setup}
\label{sec:setup}

\paragraph{Tasks and data.}
We use the four environments and offline datasets evaluated by LeWM~\cite{maes2026lewm}. In \emph{Push-T}~\cite{chi2023diffusionpolicy}, an agent pushes a T-shaped block to a target pose. In \emph{Two-Room}, a point agent navigates through a doorway between two rooms. \emph{Cube}, from OGBench~\cite{park2025ogbench}, requires a robotic arm to pick and place a cube. Finally, in \emph{Reacher}, from DeepMind Control~\cite{tassa2018dmc}, a two-joint arm moves to a target coordinate. Training utilizes the provided observations and actions.

\vskip 0.3cm
\noindent\textbf{Evaluation protocol.}
For Push-T, Cube, Reacher, and Two-Room (near), start and goal states are separated by 25 environment steps along a dataset trajectory, granting the agent a 50-step execution budget. Two-Room (far) evaluates longer-horizon planning, using a 100-step goal offset and a 150-step execution budget.

\vskip 0.3cm
\noindent\textbf{Baselines.}
We compare against LeWM~\cite{maes2026lewm}, PLDM~\cite{sobal2025pldm}, and DINO-WM~\cite{zhou2025dinowm}. The Push-T accuracy--latency comparison additionally includes JEPA-WM~\cite{terver2025jepawm} and Sparse Imagination~\cite{chun2026sparseimagination}. Frozen Eyes uses nonlinear adapters on Push-T and Reacher, and linear adapters on Two-Room and Cube; we compare adapter choices in Section~\ref{sec:encoders}.

\vskip 0.3cm
\noindent\textbf{Encoders and readouts.} Across our experiments, we evaluate 7 visual encoders and a total of 11 encoder-readout pairs. The main text focuses on DINOv2 ViT-S, DINOv2 ViT-L, V-JEPA 2, and SigLIP~2 backbones paired with either mean pooling or $2\times2$ grid readouts, with the complete set of results deferred to the appendix.

\subsection{Planning performance and computational cost}
\label{sec:main}

\paragraph{Planning accuracy.}
Figures \ref{fig:cost-success} and \ref{fig:main} compare five representative
encoder--readout configurations.
On Push-T, Frozen Eyes with DINOv2 ViT-S and a
$2\times2$ grid readout achieves 90.0\% success, exceeding
DINO-WM (73.5\%) and PLDM (76.4\%) while approaching
LeWM (93.8\%).
Using ViT-L raises success to 91.4\%.
These results show that compressing frozen visual features
to a single planning state can preserve the information
needed for contact-rich planar manipulation.

The relative performance depends on the environment.
On Two-Room, V-JEPA~2 mean features achieve 97.8\%
success on near goals and 67.7\% on distant goals.
The latter substantially exceeds LeWM's 17.8\%
and approaches DINO-WM's 71.8\%, showing that a compact
state can support navigation to distant goals.
On Reacher, the five configurations achieve
85.3--86.5\% success, comparable with LeWM (85.3\%)
and above DINO-WM (80.0\%) and PLDM (78.1\%).
Cube remains more challenging: Frozen Eyes trails
DINO-WM (75.8\%), and increasing the DINOv2 encoder
size does not close the gap.

\vskip 0.3cm
\noindent\textbf{Planning latency.}
\label{sec:cost}
By operating entirely on compact states, repeated prediction during action search becomes highly inexpensive. At the standard CEM budget, the planner evaluates 300 candidate action sequences, each spanning five prediction steps, over 30 iterations. We measure planning latency on a single NVIDIA RTX A6000 in FP32, inclusive of encoding the current and goal images (Figure~\ref{fig:cost-success} and Table~\ref{tab:planning-latency}). Using DINOv2 ViT-S, Frozen Eyes plans in $0.63$\,s, matching the speed of end-to-end methods like LeWM ($0.60$\,s) and PLDM ($0.62$\,s). In contrast, DINO-WM and JEPA-WM require $131.8$\,s and $117.5$\,s respectively, making Frozen Eyes roughly $209\times$ and $187\times$ faster under the same search budget.

Changing the spatial readout configuration for a given encoder has a negligible effect on planning latency; for instance, DINOv2 ViT-S requires roughly $0.62$\,s per plan whether using a \texttt{[CLS]} token, mean pooling, or a $2\times2$ grid. However, scaling the encoder to DINOv2 ViT-L increases total planning latency to $0.71$\,s, while VideoFlexTok requires $1.05$\,s (Table \ref{tab:planning-latency}).

\begin{figure}[t]
  \centering
  \begin{tikzpicture}
    \begin{semilogxaxis}[
      width=\linewidth, height=4.5cm,
      xlabel={Seconds per plan (log scale)},
      ylabel={Success (\%)},
      xmin=0.04, xmax=200, ymin=10, ymax=100,
      grid=major, grid style={gray!20},
      tick label style={font=\footnotesize},
      label style={font=\small},
      legend style={
        at={(0.5,-0.32)}, anchor=north, legend columns=3,
        font=\scriptsize, draw=none,
        /tikz/every even column/.append style={column sep=6pt}
      },
      every axis plot/.append style={thick, mark size=1.8pt},
    ]
      \addplot[red!80!black, mark=*] coordinates
        {(0.07,64) (0.12,74) (0.13,76) (0.22,85) (0.63,90.0)};
      \addlegendentry{Frozen Eyes (Ours)}

      \addplot[blue!70!black, mark=square*] coordinates
        {(0.06,56) (0.10,75) (0.11,78) (0.20,87) (0.60,93.8)};
      \addlegendentry{LeWM}

      \addplot[gray!80!black, mark=x] coordinates
        {(0.06,46) (0.11,66) (0.12,72) (0.21,72) (0.62,76.4)};
      \addlegendentry{PLDM}

      \addplot[orange!90!black, dashed, mark=diamond*] coordinates
        {(8.86,25) (21.83,32) (50.31,60) (131.8,73.5)};
      \addlegendentry{Sparse Imagination}

      \addplot[green!50!black, mark=triangle*] coordinates
        {(9.4,32) (18.8,40) (22.1,48) (44.3,56) (131.8,73.5)};
      \addlegendentry{DINO-WM}

      \addplot[violet, mark=pentagon*] coordinates
        {(8.3,46) (16.6,60) (19.5,60) (39.0,65) (117.5,71.0)};
      \addlegendentry{JEPA-WM}
    \end{semilogxaxis}
  \end{tikzpicture}
  \caption{\textbf{Success versus planning time on Push-T.}
  Latency is measured on
  one RTX A6000 in FP32.
  Solid curves connect CEM budgets
  $128{\times}5$, $300{\times}5$, $128{\times}10$,
  $300{\times}10$, and $300{\times}30$
  (candidate sequences $\times$ search iterations),
  in increasing order of latency.
  Frozen Eyes uses DINOv2 ViT-S  $2{\times}2$ grid.
  Sparse Imagination retains 26, 64, 128, and all 256
  patch tokens at $300{\times}30$ budget.}
  \label{fig:latency}
\end{figure}
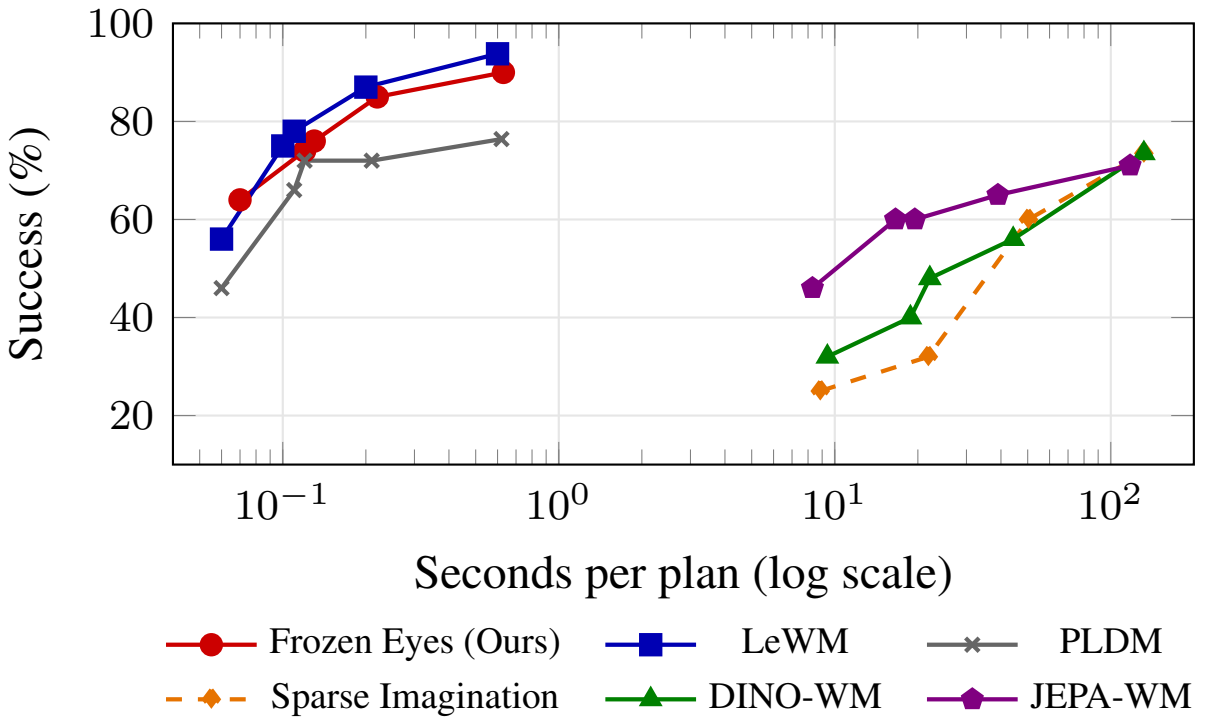

We also examine the latency--success trade-off across smaller search budgets (Figure~\ref{fig:latency}). Frozen Eyes and LeWM yield highly similar trade-off curves. By reducing the search to 300 candidates over just 10 iterations, Frozen Eyes retains an 85\% success rate while dropping planning time to $0.22$\,s—still exceeding the success rates of DINO-WM and JEPA-WM at their full budgets. While dropping patch tokens via sparsification can also accelerate search for patch-based models, it yields a much less favorable trade-off. For example, by retaining 26 of DINO-WM's 256 tokens, Sparse Imagination reduces its planning time to $8.86$\,s, but success collapses to 25\%, and it remains roughly $14\times$ slower than Frozen Eyes.

\vskip 0.3cm
\noindent\textbf{Downstream training cost.}
Benefiting from the frozen pretrained encoder, Frozen Eyes also reduces downstream training time (Figure~\ref{fig:cost-success}). For DINOv2 ViT-S with a $2\times2$ grid readout, offline feature extraction for the entire training set averages 12 minutes, and joint adapter--predictor training takes 97 minutes, totaling approximately 1.8 hours. This is $5.2\times$ faster than LeWM (9.4 hours), $5.6\times$ faster than PLDM (10.1 hours), and vastly faster than DINO-WM (31 hours). 
Across our five representative Frozen Eyes configurations, total training time ranges from 1.8 to 3.4 hours. Naturally, larger encoders require more time for the initial offline image encoding (Table~\ref{tab:training-time}); however, even the most computationally demanding configuration (VideoFlexTok) takes only 8 hours, remaining faster than all evaluated baselines. We note that these measurements exclude the encoder pretraining cost, as they are used off-the-shelf.

\subsection{Diagnosing the performance on Cube}
\label{sec:cube-diagnosis}

On Cube, Frozen Eyes achieves 67.0--68.3\% success, trailing LeWM (69.0\%) and DINO-WM (75.8\%) (Figure \ref{fig:main}). Increasing the spatial readout to a $4\times 4$ grid provides minimal benefit (Table~\ref{tab:cube-cost}). Since we share DINO-WM's visual backbone, we investigate whether this gap stems from inaccurate dynamics predictions or a planning objective that ignores precise cube placement.

\begin{figure}[t]
    \centering
    \includegraphics[width=\linewidth]{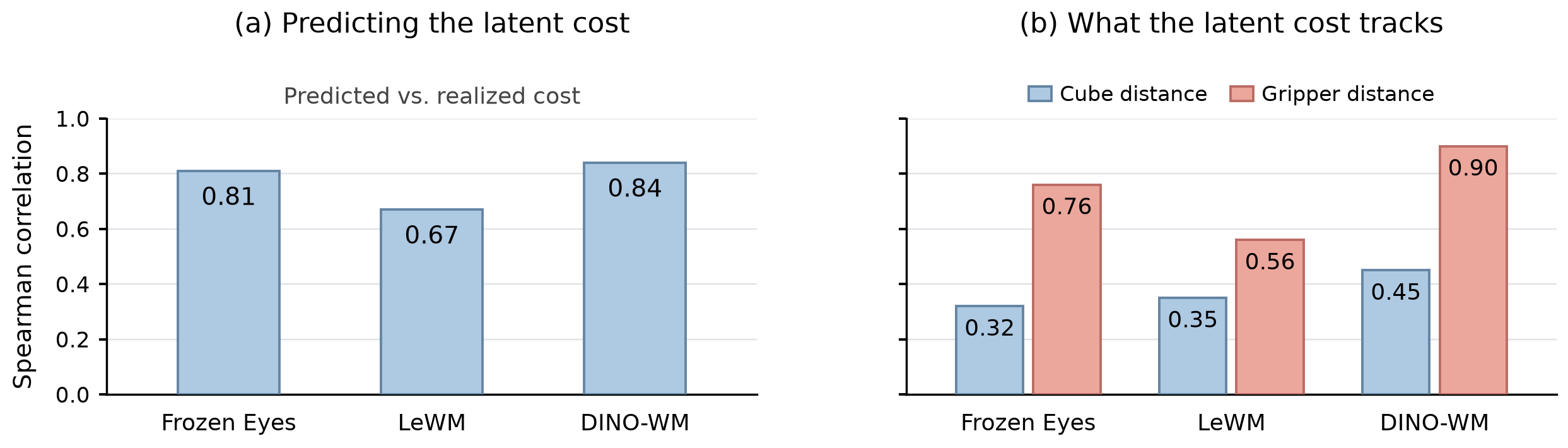}
    \caption{\textbf{Latent cost tracks the gripper more closely than the cube.} Left: Spearman correlation between predicted and realized latent costs. Right: Correlation of the realized latent cost with ground-truth cube and gripper distances to their respective goals.}
    \label{fig:cube-diagnosis}
\end{figure}

\vskip 0.3cm
\noindent\textbf{What does the planning cost measure?}
We compare predicted candidate costs against realized costs, computed by executing the same actions in the simulator and encoding the true observations, to see if the models are imagining the wrong futures or optimizing the wrong cost function. Figure~\ref{fig:cube-diagnosis} (Left) shows these costs correlate strongly across all three models, indicating that predicted costs capture much of the realized cost ordering.

The problem lies in what the cost function \eqref{eq:planning-cost} prioritizes. As shown in Figure~\ref{fig:cube-diagnosis} (Right), realized costs track the gripper's distance far more closely than the cube's. Because of this, the planner often minimizes the cost simply by moving the empty gripper to the target location. Since this happens across Frozen Eyes, LeWM, and DINO-WM, it points to the cost function \eqref{eq:planning-cost} as a contributing bottleneck in Cube.

\vskip 0.3cm
\noindent\textbf{A cube-aware cost function.}
To test if emphasizing cube placement improves planning, we fit a linear readout $q(s)=B^\top s+b$ from each model's fixed representation (the 192-dimensional state for Frozen Eyes) to the true 3D cube position. We then replace the standard planning objective with
\begin{equation}
    C_{\mathrm{cube}} = \lVert q(\tilde{s}_{t+R})-q(s_g)\rVert_2^2 + \beta \lVert \tilde{s}_{t+R}-s_g\rVert_2^2,
    \label{eq:cost-cube}
\end{equation}
with $\beta=0.3$. The first term penalizes the cube's predicted Euclidean displacement from its goal, while the second retains the original latent distance.

\begin{table}[t]
\centering
\small
\setlength{\tabcolsep}{4pt}
\begin{tabular}{@{}lcc@{}}
\toprule
Model/Readout & Default & Cube-aware \\
\midrule
Frozen Eyes, $2{\times}2$ grid & 68.3\sd{0.8} & 74.8\sd{1.2} \\
Frozen Eyes, $4{\times}4$ grid & 71.2\sd{0.8} & 76.7\sd{2.0} \\
LeWM & 69.0\sd{3.3} & 76.3\sd{1.9} \\
DINO-WM & 75.8\sd{1.3} & 77.5\sd{1.3} \\
\bottomrule
\end{tabular}
\caption{\textbf{Emphasizing cube placement improves planning.} Success (\%) on the Cube task (mean $\pm$ std). Frozen Eyes uses a frozen DINOv2 ViT-S encoder. Cube-aware planning uses the composite cost from \eqref{eq:cost-cube} while keeping the world model weights completely fixed.}
\label{tab:cube-cost}
\end{table}
As Table~\ref{tab:cube-cost} shows, the cube-aware objective increases success across the board. The $2{\times}2$ and $4{\times}4$ Frozen Eyes configurations improve by 6.5 and 5.5 percentage points, and LeWM by 7.3 points, allowing both approaches to catch up to DINO-WM. This tells us that the compact state actually contains the necessary spatial details, but the standard latent distance metric struggles to use them—a limitation affecting both frozen and end-to-end models alike. Since fitting the readout depends on privileged simulator labels, we treat this as a diagnostic result rather than a practical reward-free planner.

\subsection{Spatial readout and task-dependent adaptation}
\label{sec:encoders}

\paragraph{Spatial readout.}
Retaining coarse spatial information improves planning across several frozen backbones. On Push-T, for instance, V-JEPA~2 performs much better with a $2\times2$ grid than with global mean pooling (Figure~\ref{fig:cost-success}). Because a $2\times2$ grid concatenates four tokens, it naturally requires a larger adapter network, raising an obvious question: does the grid win because it preserves spatial geometry, or simply because it adds more parameters?

\begin{table}[b]
\centering
\small
\setlength{\tabcolsep}{3pt}
\begin{tabular}{@{}llrc@{}}
\toprule
Readout & Adapter & Params & Success (\%) \\
\midrule
CLS & $3\times2048$ & 9.65M & 83.6\sd{1.3}$^*$ \\
CLS & $3\times2324$ & 12.22M & 84.3\sd{2.3} \\
Mean & $3\times2048$ & 9.65M & 80.8\sd{3.0}$^*$ \\
Mean & $3\times2324$ & 12.22M & 81.2\sd{3.8} \\
$2\times2$ grid & $3\times2048$ & 12.23M & 90.0\sd{2.6}$^*$ \\
\bottomrule
\end{tabular}
\caption{\textbf{Spatial readouts retain an advantage
after matching adapter capacity.}
Push-T success (\%), mean $\pm$ std, using 
DINOv2 ViT-S encoder.
Adapter gives hidden-layer count $\times$ width;
Params counts adapter parameters.
$^{*}$ marks default configurations.}
\label{tab:compression}
\end{table}
To find out, we widened the CLS and mean adapters to match the exact parameter count of the grid adapter, leaving all else equal. As Table~\ref{tab:compression} shows, throwing more capacity at the global readouts provides almost no benefit. The $2\times2$ grid retains its substantial lead, confirming that the performance boost comes directly from preserving spatial structure rather than just scaling up the adapter.

\vskip 0.3cm
\noindent\textbf{Adapter choice.}
The optimal adapter is task-dependent: MLPs dominate Push-T and Reacher, whereas linear adapters excel in simple navigation (Two-Room) and spatial placement (Cube) (see Table \ref{tab:adapter_rule}). This points to a trade-off between dynamics prediction and cost alignment (Table \ref{tab:adapter_diagnosis}).
The MLP predicts more accurately, but its planning cost loses alignment with true distance as states move apart.
The linear adapter predicts less accurately but keeps a cost aligned with true distance over far-apart states, even where the raw frozen features do not.
This trade-off yields a simple selection heuristic requiring no environment interaction.
After training the linear adapter, we compute $\rho = \mathbb{E}\,\|\tilde s_{t+5} - s_{t+5}\|^2/\mathbb{E}\,\|s_{t} - s_{t+5}\|^2$ on validation data, where $\tilde s_{t+5}$ is the model's autoregressive five-step prediction from $s_t$; $\rho$ measures the fraction of the five-step state change that the model fails to predict.
If $\rho \le 5\%$, indicating dynamics the linear adapter can predict well, we use it; otherwise, we use the MLP. As shown in Tables \ref{tab:adapter_rule} and \ref{tab:adapter_rule_all}, this rule successfully identifies the winning architecture across almost all tested tasks and encoders.

\begin{table}[t]
\centering
\small
\setlength{\tabcolsep}{3pt}
\begin{tabular}{@{}llccll@{}}
\toprule
& & & & \multicolumn{2}{c}{Success (\%)} \\
\cmidrule(l){5-6}
Encoder & Task & $\rho$ (\%) & Pick & MLP & Linear \\
\midrule
DINOv2  & Push-T         &  6.7 & MLP    & \textbf{90.0}\sd{2.6} & 67.3\sd{1.9} \\
                 $2{\times}2$   & Two-Room (far) &  2.4 & Linear & 16.3\sd{2.7} & \textbf{37.5}\sd{1.7} \\
                    & Cube           &  2.0 & Linear & 65.0\sd{1.5} & \textbf{68.3}\sd{0.8} \\
                    & Reacher        &  7.6 & MLP    & \textbf{85.8}\sd{2.7} & 83.5\sd{2.9} \\
\midrule
\multicolumn{6}{@{}l}{\emph{Held out}} \\
V-JEPA          & Push-T         & 10.4 & MLP    & \textbf{76.0}\sd{1.8} & 54.5\sd{2.1} \\
      mean              & Two-Room (far) &  3.0 & Linear & 16.7\sd{2.0} & \textbf{68.5}\sd{3.2} \\
                    & Cube           &  3.7 & Linear & 65.2\sd{3.2} & \textbf{66.5}\sd{2.1} \\
                    & Reacher        &  9.4 & MLP    & \textbf{87.2}\sd{1.5} & 84.0\sd{1.5} \\
\bottomrule
\end{tabular}
\caption{\textbf{Choosing the adapter from validation error alone.}
$\rho$: linear adapter's five-step validation error relative to a copy-last baseline.
Pick: linear if $\rho\le5\%$, else MLP.
Success is mean$\pm$std.
Bold marks the better adapter. Held-out set uses different seeds from experiments in Figures \ref{fig:cost-success}, \ref{fig:main}.}
\label{tab:adapter_rule}
\end{table}

\subsection{Training objective and pose accessibility}
\label{sec:ablations}
\label{sec:need-adapter}

\begin{table}[!t]
\centering
\small
\setlength{\tabcolsep}{5pt}
\renewcommand{\arraystretch}{1.08}
\begin{tabular}{@{}lcc@{}}
\toprule
 & Ours & LeWM \\
\midrule
\multicolumn{3}{@{}l}{\emph{Training objective: Success (\%) $\uparrow$}} \\[2pt]
One-step & 74.3\sd{4.1} & \textbf{93.8}\sd{2.5}$^{*}$ \\
One-step + rollout & \textbf{90.0}\sd{2.6}$^{*}$ & 72.7\sd{2.3} \\
\quad Without SIGReg & 3.3\sd{1.0} & -- \\
\midrule
\multicolumn{3}{@{}l}{\emph{Block-angle probe: MSE $\downarrow$}} \\[2pt]
One-step & 0.019 & 0.012$^*$ \\
One-step + rollout & 0.021$^*$ & 0.351 \\
\midrule
\multicolumn{3}{@{}l}{\emph{Prediction head: Success (\%) $\uparrow$}} \\[2pt]
Linear & \textbf{90.0}\sd{2.6}$^{*}$ & 93.0\sd{1.7} \\
MLP + BatchNorm & 83.8\sd{2.4} & \textbf{93.8}\sd{2.5}$^{*}$ \\
\bottomrule
\end{tabular}
\caption{\textbf{Training objectives and prediction heads
affect planning and pose accessibility.}
Success (\%) is mean $\pm$ std; block-angle MSE measures
orientation recovery from each learned representation.
Frozen Eyes uses DINOv2 ViT-S $2\times2$ grid readout.
$^{*}$ marks default settings.}
\label{tab:ablations}
\label{tab:objective-main}
\label{tab:head_swap}
\end{table}

\paragraph{Training objective and predictor head.}
Rollout supervision has opposite effects on the two models (\cref{tab:objective-main}): it improves Frozen Eyes but degrades LeWM's planning success. To understand why, we probed LeWM's learned representations and found that adding the rollout loss spikes block-angle MSE from 0.012 to 0.351. Because Push-T is contact-heavy and requires precise block orientation, this loss of spatial information explains LeWM's failure. In contrast, the block-angle MSE for Frozen Eyes changes little. Predictor-head architecture also diverges: Frozen Eyes performs best with simple linear projections rather than the MLP with BatchNorm head that LeWM uses.

\vskip0.3cm
\noindent \textbf{Pose accessibility.}
To verify that compressing frozen features into a 192-dimensional state preserves spatial information, we fit linear and MLP probes to the agent position, block position, and block angle on Push-T (Table \ref{tab:probe_main}).

Before adaptation, the $2{\times}2$ grid is significantly more linearly decodable than CLS or mean pooling (e.g., block angle MSE of .065 vs.\ .185 and .200). Because an MLP probe closes this gap, we conclude that global pooling retains pose but entangles it, whereas a spatial grid preserves it linearly. After adaptation, MLP-probe errors drop across all readouts, matching LeWM's accuracy. This confirms the adapter does not discard spatial information. However, adaptation decreases linear decodability for the grid (block angle MSE rises from .065 to .188), indicating the adapter reorganizes the spatial geometry nonlinearly.

Ultimately, all adapted states encode pose equally well, yet yield vastly different planning success (Table \ref{tab:encoders}). This implies that downstream performance is not bottlenecked by information retention, but rather by how these representations shape the latent cost landscape and support dynamics prediction.

\begin{table}[t]
\centering
\small
\setlength{\tabcolsep}{3.5pt}
\begin{tabular}{@{}lcccccc@{}}
\toprule
 & \multicolumn{3}{c}{Linear probe} & \multicolumn{3}{c}{MLP probe} \\
\cmidrule(lr){2-4}\cmidrule(l){5-7}
Readout & Agent & Block & Angle & Agent & Block & Angle \\
\midrule
\multicolumn{7}{@{}l}{\emph{Frozen DINOv2-S features}} \\
CLS        & .115 & .111 & .185 & .041 & .041 & .041 \\
Mean       & .105 & .052 & .200 & .047 & .022 & .044 \\
$2\times2$ & {.028} & {.018} & {.065} & .025 & .014 & .031 \\
\midrule
\multicolumn{7}{@{}l}{\emph{After adaptation (192-d planning state)}} \\
CLS        & .067 & .060 & .152 & .010 & .007 & .017 \\
Mean       & .059 & .055 & .123 & .009 & .006 & .019 \\
$2\times2$ & .055 & .083 & .188 & .004 & .006 & .021 \\
\midrule
LeWM       & .046 & .029 & .057 & .003 & .005 & .012 \\
\bottomrule
\end{tabular}
\caption{\textbf{Pose accessibility before and after adaptation.}
Standardized probe MSE ($\downarrow$) on held-out Push-T episodes. Agent and Block denote positions; Angle uses $(\sin\theta,\cos\theta)$.}
\label{tab:probe_main}
\end{table}
\subsection{Color generalization}
\label{sec:visual_gen}

\begin{figure}[t]
    \centering
    \includegraphics[width=\linewidth]{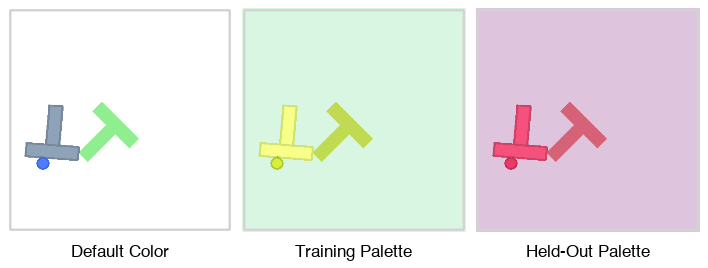}
    \caption{\textbf{Color variation on Push-T.} The same scene under default colors, a training-palette sample, and a held-out-palette sample. Only appearance changes; spatial states and physics remain unchanged.}
    \label{fig:recolor}
\end{figure}

To test visual robustness, we introduce a \textit{Recolored} training split: half the episodes retain default colors, while the rest receive random background, agent, and object hues sampled from $0\text{--}240^{\circ}$. We evaluate on default colors, the training palette ($0\text{--}240^{\circ}$), and held-out hues ($270\text{--}360^{\circ}$), keeping the underlying physics and states identical (Figure~\ref{fig:recolor}).

Trained purely on default colors, all methods degrade sharply on unseen hues (Table~\ref{tab:colour}). Held-out success collapses to 17.3\% for Frozen Eyes, 4.2\% for LeWM, and 37.3\% for DINO-WM. Recolored training rescues both frozen-feature methods: Frozen Eyes recovers to 56.5\% on held-out hues (matching DINO-WM's 54.7\%) while preserving 87.0\% success on default colors. In contrast, LeWM completely fails to generalize (4.2\%) despite seeing the same diverse training palette, highlighting a vulnerability of this end-to-end architecture to visual shifts.

\vskip0.3cm
\noindent\textbf{Cost of augmentation.}
On-the-fly image augmentation would require repeated evaluation of the frozen visual backbone during training, reducing the computational benefit of feature caching. We instead precompute and cache features for a fixed set of recolored observations. On Push-T, this adds 7.3\,min of preprocessing and 1.4\,GB of storage. This approach limits augmentation diversity but substantially improves held-out color performance while retaining the efficiency of training on cached features.

\begin{table}[t]
\centering
\small
\setlength{\tabcolsep}{4pt}
\begin{tabular}{@{}llccc@{}}
\toprule
 & & \multicolumn{3}{c}{Evaluation colors} \\
\cmidrule(l){3-5}
Model & Training & Default & Training & Held-out \\
\midrule
\multirow{2}{*}{Ours}    & Standard  & 90.0\sd{2.6} & 19.7\sd{3.7} & 17.3\sd{3.6} \\ 
& Recolored & 87.0\sd{2.6} & \textbf{64.5}\sd{3.8} & \textbf{56.5}\sd{0.5} \\
\midrule
\multirow{2}{*}{LeWM}    & Standard  & \textbf{93.8}\sd{2.5} & 3.7\sd{1.8} & 4.2\sd{1.9} \\
 & Recolored & 84.8\sd{2.9} & 2.7\sd{1.0} & 4.2\sd{0.6} \\
\midrule
\multirow{2}{*}{DINO-WM} & Standard  & 73.5\sd{2.6} & 38.7\sd{8.1} & 37.3\sd{7.6} \\
& Recolored & 62.7\sd{2.3} & 60.0\sd{9.2} & 54.7\sd{4.2} \\
\bottomrule
\end{tabular}
\caption{\textbf{Color generalization on Push-T.} Success (\%), mean $\pm$ std, evaluated under default colors, training-palette colors, and held-out colors. Recolored training utilizes hues $0\text{--}240^\circ$; held-out hues span $270\text{--}360^\circ$.}
\label{tab:colour}
\end{table}
\section{Limitations and conclusion}
\label{sec:conclusion}

\paragraph{Limitations.}
We evaluate in simulated environments with fixed cameras, leaving real-world deployment and dynamic viewpoints to future work. While compact states enable highly efficient planning, success on spatially demanding tasks like Cube still trails the strongest patch-based baselines. Furthermore, our diagnostics show standard latent distances struggle to fully exploit preserved spatial information, motivating better reward-free planning objectives. Finally, extending short-horizon CEM planner to long-horizon remains an open challenge.

\vskip0.3cm
\noindent\textbf{Conclusion.}
Frozen Eyes demonstrates that latent planning with frozen visual encoders can succeed without propagating dense patch features through imagined rollouts. Using only a fixed spatial readout, a lightweight adapter, and a compact predictor, our approach achieves sub-second action search and substantially lowers training costs. By adapting the architecture to the task—such as pairing coarse grids with nonlinear adapters for contact-rich environments, or using linear adaptation for navigation—we show that compact frozen states offer an efficient and practical foundation for model-based control.

\section*{LLM Usage Statement}
During the preparation of this work, the authors utilized generative AI tools in two capacities. First, commercial large language model (Gemini and Claude) were used to refine the grammar, clarity, and conciseness of author-written drafts across the manuscript. Second, an AI coding assistant (Claude Code) was used during the research phase to assist with debugging experimental scripts. All core ideation, architectural design, data analysis, and scientific conclusions were performed entirely by the authors, who reviewed and take full responsibility for all final text and code.

\section*{Acknowledgment}
This work was supported by the U. S. Army Research Laboratory and the U. S. Army Research Office
under Grant W911NF2010219, Office of Naval Research under Grant N000142412673, and NSF.

\bibliographystyle{ieeenat_fullname}
\bibliography{main}

\maketitlesupplementary

This supplement complements the main paper in four parts.
\Cref{sec:supp-impl} describes the frozen encoders, readouts, and
model. \Cref{sec:supp-encoders} reports results for every
encoder--readout pair, together with planning latency and training
cost. \Cref{sec:supp-adapter} analyzes the choice between linear and
nonlinear adapters and evaluates the selection rule of Section \ref{sec:encoders}.
\Cref{sec:supp-ablation-details} gives pose probes, a state-dimension
ablation, and details of the Cube cost diagnostic.
Code will be released with the paper.

\section{Encoders and model}
\label{sec:supp-impl}

\subsection{Frozen encoders and readouts}
\label{sec:supp-feature-extraction}

We evaluate seven pretrained visual encoders:
DINOv2~\cite{oquab2024dinov2} ViT-S/14 and ViT-L/14 (with registers),
V-JEPA~2~\cite{assran2025vjepa2} ViT-L,
SigLIP~2~\cite{tschannen2025siglip2} B/16,
VideoFlexTok~\cite{atanov2026videoflextok},
FlexTok~\cite{bachmann2025flextok}, and
SD-VAE~\cite{rombach2022ldm}.
We use the released weights and never update them.

Every observation is encoded on its own, at the resolution and with
the normalization each encoder expects. V-JEPA~2 takes video clips,
so we repeat the single frame to fill its two-frame input; no
neighboring frames are used.

\begin{figure}[t]
\centering
\includegraphics[width=\linewidth]{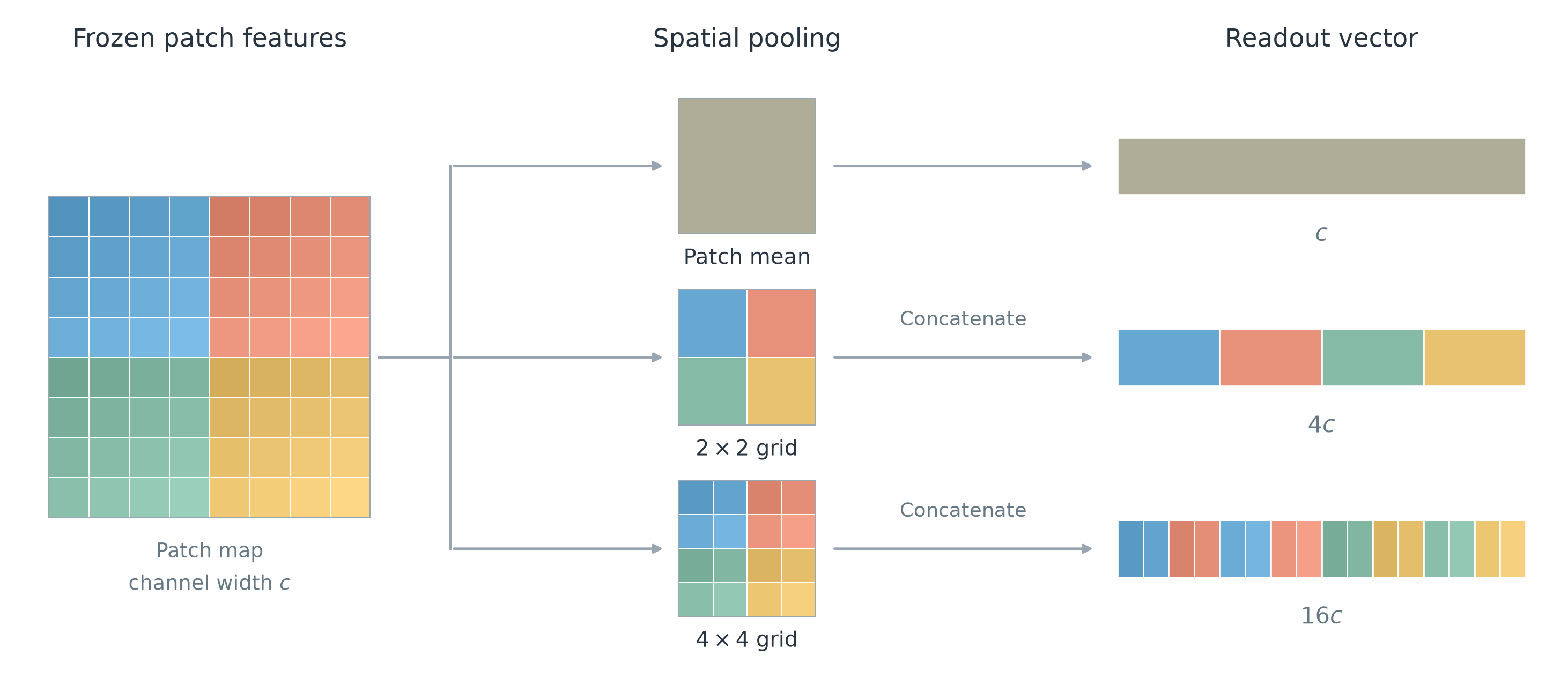}
\caption{\textbf{From spatial features to one planning state.}
Each row is a different readout of the same frozen patch map.
Mean pooling averages all patches into one vector. Grid pooling
averages the patches inside each spatial cell and concatenates the
cell vectors in a fixed spatial order, so coarse layout is kept.
Every readout is normalized and adapted to a single
192-dimensional state. Colors are schematic.}
\label{fig:spatial-readouts}
\end{figure}

A readout turns the encoder output into one feature vector
(\cref{fig:spatial-readouts}).
\emph{Summary} readouts use a single global vector: the \texttt{[CLS]} for
DINOv2 and the pooled output for SigLIP~2.
\emph{Mean} readouts average all patch features.
\emph{Grid} readouts average patches within each cell of a
$g\times g$ grid and concatenate the cell features in spatial order,
as in single-level spatial pyramid pooling~\cite{he2015spp}.
VideoFlexTok and FlexTok produce ordered register tokens; we use the
first register, which carries the coarsest description of the image.
For SD-VAE, we average-pool the latent map to $8\times8$ and flatten it.
\Cref{tab:encoders} lists the resulting feature width $m$ for each
readout. All readouts are then mapped to the same 192-dimensional
planning state.

\begin{table*}[t]
\centering
\small
\setlength{\tabcolsep}{4pt}
\begin{tabular}{@{}llrccccc@{}}
\toprule
& & & & \multicolumn{2}{c}{Two-Room} & & \\
\cmidrule(lr){5-6}
Encoder & Readout & $m$ & Push-T & near & far & Cube & Reacher \\
\midrule
DINOv2 ViT-S & CLS & 384
& $83.6\pm1.3$ & $79.0\pm6.9$ & $20.5\pm0.5$
& $63.0\pm1.8$ & $87.3\pm1.2$ \\
& mean & 384
& $80.8\pm3.0$ & $82.7\pm4.5$ & $20.0\pm1.3$
& $65.2\pm0.3$ & $87.7\pm1.3$ \\
& $2\times2$ & 1536
& $90.0\pm2.6$ & $93.8\pm3.5$ & $37.5\pm1.7$
& $68.3\pm0.8$ & $85.8\pm2.7$ \\
DINOv2 ViT-L & $2\times2$ & 4096
& $91.4\pm2.1$ & $96.8\pm1.3$ & $51.2\pm3.3$
& $68.0\pm3.5$ & $86.5\pm1.7$ \\
V-JEPA~2 ViT-L & mean & 1024
& $77.0\pm1.5$ & $97.8\pm1.0$ & $67.7\pm3.6$
& $67.0\pm2.5$ & $86.5\pm2.3$ \\
& $2\times2$ & 4096
& $87.8\pm2.9$ & $97.3\pm1.2$ & $62.0\pm1.8$
& $67.3\pm3.9$ & $86.1\pm2.3$ \\
SigLIP~2 B/16 & pooled & 768
& $70.7\pm3.6$ & $87.7\pm5.5$ & $22.5\pm3.0$
& $66.8\pm3.3$ & $85.5\pm2.3$ \\
& $2\times2$ & 3072
& $89.1\pm2.1$ & $97.8\pm1.9$ & $52.2\pm1.5$
& $67.2\pm1.9$ & $85.3\pm2.8$ \\
VideoFlexTok & first register & 1152
& $86.8\pm2.8$ & $89.3\pm2.8$ & $27.7\pm2.8$
& $65.5\pm2.1$ & $88.8\pm1.0$ \\
FlexTok & first register & 1152
& $76.4\pm2.7$ & $91.3\pm2.0$ & $31.8\pm1.8$
& $65.8\pm0.8$ & $86.7\pm2.9$ \\
SD-VAE & pooled & 256
& $55.6\pm4.4$ & $92.7\pm1.8$ & $32.5\pm1.8$
& $66.8\pm2.9$ & $87.7\pm2.4$ \\
\bottomrule
\end{tabular}
\caption{\textbf{Planning success for every frozen encoder and readout.}
Success (\%), mean $\pm$ std.
$m$ is the feature width before the adapter maps it to the
192-dimensional planning state.
Push-T and Reacher use the MLP adapter, Two-Room and Cube use the linear adapter.
}
\label{tab:encoders}
\end{table*}

\subsection{Adapter, predictor, and training}
\label{sec:supp-rollout}

\paragraph{Adapter.}
The linear adapter is an affine map. Before training, it is
rescaled so that each output coordinate has roughly zero mean and
unit variance on training features.
The nonlinear (MLP) adapter adds a residual branch to this affine map:
LayerNorm, three GELU hidden layers of width 2048, and a linear output
layer. The output layer starts at zero, so training begins from the
affine map and the MLP branch learns a correction.
For the capacity control in Table~\ref{tab:compression}, the \texttt{[CLS]} and mean adapters use
hidden width 2324 instead of 2048. This raises their size from
9.65\,M to 12.22\,M parameters, matching the 12.23\,M of the
$2\times2$ adapter.

\paragraph{Predictor.}
The predictor is LeWM's six-block causal transformer, with actions
injected through AdaLN-zero~\cite{peebles2023dit}
(Table \ref{tab:supp-hparams}). Frozen Eyes replaces LeWM's input and
output layers with linear projections. The head ablation in Table~\ref{tab:head_swap}
restores LeWM's MLP and BatchNorm output head.

\paragraph{Training windows.}
Each training example is a window of six consecutive observations
and the five action blocks between them. The two prediction losses
use the same window in different ways.
The one-step loss sees the true states as context and supervises the
first three transitions.
The rollout loss starts from the first state and predicts all five
following states, feeding each prediction back as input, exactly as
the planner does at test time.
Gradients flow through the target states and through every step of
the rollout. SIGReg is applied
separately to the batch of states at each of the six positions in
the window, and the six terms are averaged.

\begin{table}[t]
\centering
\small
\setlength{\tabcolsep}{3pt}
\begin{tabular}{@{}ll@{}}
\toprule
Setting & Value \\
\midrule
Planning-state dimension & 192 \\
Maximum predictor history $H$ & 3 \\
Training rollout length $R$ & 5 \\
Action block & 5 \\
Predictor blocks / state width & 6 / 192 \\
Attention heads / head width & 16 / 64 \\
Predictor MLP width / dropout & 2048 / 0.1 \\
Nonlinear adapter hidden layers & $3\times2048$ \\
Rollout / SIGReg weights & 1 / 0.09 \\
Batch size & 128 \\
Training iterations &  60{,}000 \\
Optimizer & AdamW \\
Learning rate / weight decay & $10^{-4}$ / $10^{-3}$ \\
Warm-up & 1000 updates \\
\bottomrule
\end{tabular}
\caption{\textbf{Training configuration.}}
\label{tab:supp-hparams}
\end{table}

\section{Complete results and costs}
\label{sec:supp-encoders}

\subsection{All encoder--readout pairs}

\Cref{tab:encoders} extends the representative configurations in
the main paper to all 11 encoder--readout pairs. Four patterns stand out.

\emph{Spatial grids help most on Push-T and Two-Room (far).}
Replacing a global readout with a $2\times2$ grid raises Push-T
success for every encoder where both are available: DINOv2 ViT-S
(83.6/80.8 to 90.0), V-JEPA~2 (77.0 to 87.8), and SigLIP~2
(70.7 to 89.1). On distant Two-Room goals, the grid more than doubles
success for SigLIP~2 (22.5 to 52.2) and nearly doubles it for
DINOv2 ViT-S (20.5 to 37.5).

\emph{Encoder choice matters most on Two-Room (far).}
Success on distant goals ranges from 20.0\% to 67.7\%, and V-JEPA~2
is best with either readout. Near goals are solved well by most
encoders.

\emph{Cube and Reacher are insensitive to the encoder.}
All pairs fall within 63.0--68.3\% on Cube and 85.3--88.8\% on
Reacher, so neither the readout nor the encoder explains the
remaining gap to DINO-WM on Cube (\cref{sec:supp-cube-diagnosis}).

\emph{A larger encoder helps selectively.}
Moving from DINOv2 ViT-S to ViT-L improves Push-T slightly
(90.0 to 91.4) and Two-Room (far) markedly (37.5 to 51.2), but leaves
Cube and Reacher essentially unchanged.

\subsection{Planning latency and downstream training cost}
\label{sec:supp-time}

\Cref{tab:planning-latency} gives the time per planning call for
every encoder at the full CEM budget. Each call includes encoding the
current and goal images, all predictor rollouts, cost evaluation,
and CEM updates; simulator steps are excluded. Because candidate
rollouts never touch the encoder, latency depends mainly on encoder
size: all DINOv2 ViT-S and SigLIP~2 readouts take 0.63--0.64\,s,
the ViT-L encoders take 0.71--0.73\,s, and the VideoFlexTok takes
up to 1.05\,s. All remain more than $100\times$ faster than DINO-WM
and JEPA-WM.

\Cref{tab:training-time} splits training cost into two stages.
\emph{Encode} runs the frozen encoder once over the training set;
\emph{Train} fits the adapter and predictor on the stored features.
Training takes 94--115\,min for every encoder, so the differences in
total cost come almost entirely from encoding. Even the slowest
configuration, VideoFlexTok at 8.0\,h, trains faster than every
baseline.

\begin{table}[t]
\centering
\small
\setlength{\tabcolsep}{4pt}
\begin{tabular}{@{}lc@{}}
\toprule
Model / readout & s / plan $\downarrow$ \\
\midrule
DINOv2 ViT-S, CLS          & $0.629 \pm 0.001$   \\
DINOv2 ViT-S, mean         & $0.628 \pm 0.002$  \\
DINOv2 ViT-S, $2{\times}2$ & $0.632 \pm 0.001$  \\
DINOv2 ViT-L, $2{\times}2$ & $0.714 \pm 0.002$  \\
V-JEPA 2, mean             & $0.727 \pm 0.001$   \\
V-JEPA 2, $2{\times}2$     & $0.724 \pm 0.001$  \\
SigLIP 2, pooled           & $0.638 \pm 0.001$  \\
SigLIP 2, $2{\times}2$     & $0.638 \pm 0.001$  \\
VideoFlexTok               & $1.050 \pm 0.002$   \\
FlexTok                    & $0.896 \pm 0.002$  \\
SD-VAE                     & $0.713 \pm 0.001$  \\
\midrule
LeWM                       & $0.599 \pm 0.002$  \\
PLDM                       & $0.616 \pm 0.002$  \\
DINO-WM                    & $131.80 \pm 0.12$  \\
JEPA-WM                    & $117.54 \pm 0.07$  \\
\bottomrule
\end{tabular}
\caption{\textbf{End-to-end planning latency on Push-T.}
Seconds per CEM call (mean $\pm$ std) at the full budget of 300
candidates and 30 iterations, including encoding of the current and
goal images. Measured on one RTX A6000 in FP32 after a warm-up call.}
\label{tab:planning-latency}
\end{table}

\begin{table}[t]
\centering
\small
\setlength{\tabcolsep}{4pt}
\begin{tabular}{@{}lrrr@{}}
\toprule
Encoder / readout & Encode & Train & Total \\
                 & (min)  & (min) & (h) \\
\midrule
DINOv2 ViT-S, CLS          & 11  & 104 & 1.9 \\
DINOv2 ViT-S, mean         & 11  & 96  & 1.8 \\
DINOv2 ViT-S, $2\times2$   & 12  & 97  & 1.8 \\
DINOv2 ViT-L, $2\times2$   & 80  & 100 & 3.0 \\
V-JEPA~2, mean             & 88  & 97  & 3.1 \\
V-JEPA~2, $2\times2$       & 89  & 115 & 3.4 \\
SigLIP~2, pooled           & 22  & 100 & 2.0 \\
SigLIP~2, $2\times2$       & 22  & 98  & 2.0 \\
VideoFlexTok              & 387 & 95  & 8.0 \\
FlexTok                   & 294 & 94  & 6.5 \\
SD-VAE                    & 129 & 97  & 3.8 \\
\midrule
PLDM                      & -- & -- & 10.1 \\
LeWM         & -- & -- & 9.4 \\
DINO-WM         & -- & -- & 31 \\
\bottomrule
\end{tabular}
\caption{\textbf{Downstream training time on Push-T.}
\emph{Encode}: one pass of the frozen encoder over the training set.
\emph{Train}: adapter and predictor training on the stored features.
Baselines are trained end to end, so only their total is reported.
Pretraining of the visual encoders is excluded for all methods.
Measured on one RTX A6000.}
\label{tab:training-time}
\end{table}

\section{Choosing the adapter}
\label{sec:supp-adapter}

\subsection{Prediction accuracy versus cost alignment}

Section~\ref{sec:encoders} shows that the better adapter depends on the task.
\Cref{tab:adapter_diagnosis} examines why, using two properties of a
trained model. A planner needs both.
\emph{Prediction accuracy} tells it where an action sequence leads.
\emph{Cost alignment} tells it which of those outcomes is closer to
the goal; we measure it as the Spearman correlation between the
latent planning cost of a state pair and the pair's true distance.

\emph{The MLP predicts better.} Its five-step rollout error is lower
than the linear adapter's in all four cases.

\emph{The linear adapter keeps the cost meaningful far from the goal.}
With the MLP, the cost between far-apart states barely tracks their
true distance (correlation at most .07). With the linear adapter it
stays clearly positive (.15--.47). The linear adapter is also better
aligned on near pairs, but there both adapters remain informative.

\emph{The alignment comes from training, not only from the encoder.}
The \emph{Raw} columns use distances between frozen features. Raw
far-range alignment is weak in three of four cases, yet the linear
model is well aligned in all of them. The exception is Push-T with
DINOv2 $2{\times}2$, where the raw features are already well aligned
at long range (.35).

The two adapters therefore trade off: the MLP fits local dynamics
more closely but distorts long-range distances, while the linear
adapter predicts less accurately but keeps a cost that guides the
planner from far away. Which matters more depends on the task, which
motivates the selection statistic below.
Note that the rollout error here is normalized by the variance of the target
state, while $\rho$ is
normalized by a copy-last baseline.

\begin{table*}[t]
\centering
\small
\setlength{\tabcolsep}{2.5pt}
\begin{tabular}{@{}llcccccccc@{}}
\toprule
& & \multicolumn{2}{c}{Rollout err.\ $\downarrow$} & \multicolumn{3}{c}{Near alignment $\uparrow$} & \multicolumn{3}{c}{Far alignment $\uparrow$} \\
\cmidrule(lr){3-4}\cmidrule(lr){5-7}\cmidrule(l){8-10}
Task & Features & MLP & Lin. & Raw & MLP & Lin. & Raw & MLP & Lin. \\
\midrule
Push-T   & DINOv2 $2{\times}2$ & \textbf{.027} & .084 & .32 & .19 & \textbf{.44} & \textbf{.35} & .03 & .28 \\
         & V-JEPA mean         & \textbf{.045} & .138 & .23 & .23 & \textbf{.46} & $-$.06 & .07 & \textbf{.15} \\
Two-Room & DINOv2 $2{\times}2$ & \textbf{.037} & .050 & .43 & .40 & \textbf{.47} & .13 & .03 & \textbf{.31} \\
         & V-JEPA mean         & \textbf{.043} & .060 & \textbf{.77} & .41 & .64 & .07 & .06 & \textbf{.47} \\
\bottomrule
\end{tabular}
\caption{\textbf{Prediction accuracy versus cost alignment.}
\emph{Rollout error}: squared error after five autoregressive steps on
validation data, divided by the variance of the target state.
\emph{Alignment}: Spearman correlation between the planning cost of a
state pair and its true distance (pose distance on Push-T,
shortest-path distance on Two-Room).
\emph{Near} and \emph{far} pairs are the closest and farthest thirds
of pairs on Push-T, and pairs under 50\,px and over 150\,px apart on
Two-Room.
\emph{Raw}: the same correlation using squared distance between frozen
encoder features.
The MLP predicts more accurately, while the linear adapter keeps the
cost of far-apart states aligned with true distance.}
\label{tab:adapter_diagnosis}
\end{table*}

\subsection{Selection statistic and threshold}

The trade-off suggests a simple test. If the linear adapter already
predicts the dynamics well, its better-aligned cost comes at little
price and it should be used. If it predicts poorly, the planner cannot
trust its rollouts, and the MLP's accuracy matters more.

We measure this with one number computed on validation data, without
running the planner. Starting from the first state of each validation
window, the trained linear model predicts five steps ahead using the
recorded actions, feeding each prediction back as input. We define
\begin{equation}
\rho =
\frac{\mathbb{E}\|\tilde s_{t+5}-s_{t+5}\|_2^2}
     {\mathbb{E}\|s_t-s_{t+5}\|_2^2},
\end{equation}
where $\tilde s_{t+5}$ is the prediction of the encoded state
$s_{t+5}$. The denominator is the error of a copy-last baseline that
predicts no change. $\rho$ is thus the fraction of the five-step state
change that the model fails to predict: $\rho=0$ is perfect
prediction, and $\rho=1$ is no better than predicting no change, i.e., copying the first frame.
Because both terms are measured in the same state space, $\rho$ is
unaffected by the overall scale of the features and can be compared
across encoders.
The rule uses the linear adapter when $\rho\le\tau$ and the MLP
otherwise. Such a criterion needs only recorded observations and actions, without any
reward, planning run, or further environment interaction.

\paragraph{Choosing the threshold.}
On the calibration pairs in Table \ref{tab:adapter_rule_all}, we set $\tau=5\%$.

\paragraph{Held-out evaluation.}
With $\tau$ fixed, the rule picks the better adapter on 21 of 22
held-out pairs. It is correct on every push-T, Two-Room (far), and Reacher pair. The only exception is in Cube,  with the SD-VAE encoder, the rule picks the linear adapter while the MLP adapter yields a higher success rate. But
the two adapters lead to only 0.7 points difference, so
the wrong pick costs little.

\begin{table}[t]
\centering
\footnotesize
\setlength{\tabcolsep}{5pt}
\begin{tabular}{@{}llcccc@{}}
\toprule
& & & & \multicolumn{2}{c}{Success (\%)} \\
\cmidrule(lr){5-6}
Task & Features & $\rho$ (\%) & Pick & MLP & Linear \\
\midrule
\multicolumn{6}{@{}l}{\emph{Pairs used to set $\tau$}} \\
Push-T & DINOv2 CLS          & 11.5 & MLP    & \textbf{83.6} & 48.0 \\
       & DINOv2 $2\times2$   & 6.7  & MLP    & \textbf{90.0} & 67.3 \\
       & V-JEPA $2\times2$   & 6.8  & MLP    & \textbf{87.8} & 64.8 \\
       & SigLIP2 pooled      & 9.7  & MLP    & \textbf{70.7} & 37.3 \\
       & FlexTok             & 9.2  & MLP    & \textbf{76.4} & 53.7 \\
\addlinespace
Cube   & DINOv2 mean         & 3.6  & Linear & 64.8 & \textbf{65.2} \\
       & DINOv2 $2\times2$   & 2.0  & Linear & 65.0 & \textbf{68.3} \\
       & SigLIP2 $2\times2$  & 2.3  & Linear & 63.8 & \textbf{67.2} \\
       & VideoFlexTok        & 1.9  & Linear & 65.0 & \textbf{65.5} \\
\addlinespace
Two-Room & DINOv2 $2\times2$ & 2.4  & Linear & 16.3 & \textbf{37.5} \\
 (far)      & V-JEPA $2\times2$   & 2.7  & Linear & 17.2 & \textbf{62.0} \\
       & SigLIP2 $2\times2$  & 2.3  & Linear & 16.2 & \textbf{52.2} \\
       & FlexTok             & 2.8  & Linear & 14.7 & \textbf{31.8} \\
       & SD-VAE              & 1.8  & Linear & 14.7 & \textbf{32.5} \\
\addlinespace
Reacher & DINOv2 $2\times2$  & 7.6  & MLP    & \textbf{85.8} & 83.5 \\
       & V-JEPA $2\times2$   & 6.8  & MLP    & \textbf{86.1} & 83.3 \\
       & SigLIP2 $2\times2$  & 5.7  & MLP    & \textbf{85.3} & 85.0 \\
       & VideoFlexTok        & 8.7  & MLP    & \textbf{88.8} & 83.0 \\
\midrule
\multicolumn{6}{@{}l}{\emph{Held out: threshold fixed at $\tau=5\%$}} \\
Push-T & DINOv2 mean         & 11.1 & MLP    & \textbf{79.0} & 52.5 \\
       & V-JEPA mean         & 10.4 & MLP    & \textbf{76.0} & 54.5 \\
       & SigLIP2 $2\times2$  & 5.7  & MLP & \textbf{89.1} & 72.3 \\
       & VideoFlexTok        & 7.7  & MLP    & \textbf{87.8} & 64.3 \\
       & SD-VAE              & 13.0 & MLP    & \textbf{54.5} & 29.2 \\
\addlinespace
Cube   & DINOv2 CLS          & 3.0  & Linear & 61.7 & \textbf{63.0} \\
       & V-JEPA mean         & 3.7  & Linear & 65.2 & \textbf{66.5} \\
       & V-JEPA $2\times2$   & 2.0  & Linear & 65.7 & \textbf{67.5} \\
       & SigLIP2 pooled      & 5.6  & MLP     & \textbf{67.2} & 66.8 \\
       & FlexTok             & 2.4  & Linear & 63.2 & \textbf{65.8} \\
       & SD-VAE              & 1.3  & Linear$^\dagger$ & \textbf{67.2} & 66.5 \\
\addlinespace
Two-Room & DINOv2 CLS        & 3.5  & Linear & 14.0 & \textbf{20.0} \\
 (far)      & DINOv2 mean         & 3.5  & Linear & 13.7 & \textbf{20.5} \\
       & V-JEPA mean         & 3.0  & Linear & 16.7 & \textbf{68.5} \\
       & SigLIP2 pooled      & 3.5  & Linear & 14.3 & \textbf{23.7} \\
       & VideoFlexTok        & 2.5  & Linear & 13.3 & \textbf{29.2} \\
\addlinespace
Reacher & DINOv2 CLS         & 10.4 & MLP    & \textbf{87.7} & 79.2 \\
       & DINOv2 mean         & 10.6 & MLP    & \textbf{87.7} & 80.5 \\
       & V-JEPA mean         & 9.4  & MLP    & \textbf{87.2} & 84.0 \\
       & SigLIP2 pooled      & 9.3  & MLP    & \textbf{85.3} & 79.0 \\
       & FlexTok             & 9.0  & MLP    & \textbf{84.0} & 82.2 \\
       & SD-VAE              & 8.6  & MLP    & \textbf{87.8} & 83.0 \\
\bottomrule
\end{tabular}
\caption{\textbf{Adapter selection across encoder--task pairs.}
$\rho$: the linear model's five-step validation error relative to a
copy-last baseline. \emph{Pick}: the rule's choice, linear if
$\rho\le5\%$ and MLP otherwise; $^\dagger$ marks picks of the
lower-success adapter. Success is the planning success with each
adapter; bold marks the higher. Held-out set uses different seeds from experiments in Figures \ref{fig:cost-success}, \ref{fig:main}, and Table \ref{tab:encoders}.}
\label{tab:adapter_rule_all}
\end{table}

\section{Representation and planning diagnostics}
\label{sec:supp-ablation-details}

\subsection{Pose probes}

Pose probes measure how much information about the scene a
representation holds, and in what form. A \emph{linear} probe can read
out only linearly encoded information; an \emph{MLP} probe can also
recover information that is present but entangled. Comparing the two
separates whether information is present from how easy it is to use.

We probe 12,026 Push-T states from 400 expert episodes for three
properties: agent position, block position, and block angle, the
last encoded as $(\sin\theta,\cos\theta)$ to avoid the wrap-around at
$\pm\pi$. Probes are fit on 80\% of the episodes and tested on the
rest; splitting by episode keeps near-identical consecutive frames out
of both sets. Targets are standardized, so errors are comparable
across properties. Linear probes use ridge regression, and MLP probes
have two hidden layers of 512 units.
We probe both the \emph{frozen} features and the \emph{learned}
planning states after the adapter.

\Cref{tab:probe_full_lewm} gives the full results behind Table \ref{tab:probe_main},
with uncertainty, and adds VideoFlexTok. VideoFlexTok follows the same
pattern as the DINOv2 grid: after adaptation, MLP-probe errors fall,
but linear-probe errors rise, most clearly for block angle
(.099 to .304). The adapter thus keeps pose information while
reorganizing it nonlinearly.

\begin{table}[t]
\centering
\small
\setlength{\tabcolsep}{7pt}
\begin{tabular}{@{}lc@{}}
\toprule
State dimension & Push-T success (\%) \\
\midrule
64 & $85.7 \pm 1.8$ \\
192 (main benchmark) & $90.0\pm2.6$ \\
384 & $88.8 \pm 2.1$ \\
\bottomrule
\end{tabular}
\caption{\textbf{Planning-state dimension.}
Push-T success with frozen DINOv2 ViT-S $2\times 2$ grid features and the
MLP adapter, varying only the planning-state dimension.}
\label{tab:supp-capacity}
\end{table}

\begin{table*}[t]
\centering
\small
\setlength{\tabcolsep}{4pt}
\begin{tabular}{lllccc}
\toprule
Representation & State & Probe & Agent position & Block position & Block angle \\
\midrule
\multirow{4}{*}{DINOv2 ViT-S, CLS }
 & Before Adapter & Linear & $0.115 \pm 0.016$ & $0.111 \pm 0.016$ & $0.185 \pm 0.012$ \\
 & Before Adapter & MLP & $0.041 \pm 0.023$ & $0.041 \pm 0.016$ & $0.041 \pm 0.001$ \\
 & After Adapter & Linear & $0.060 \pm 0.014$ & $0.067 \pm 0.019$ & $0.152 \pm 0.013$ \\
 & After Adapter & MLP & $0.010 \pm 0.008$ & $0.007 \pm 0.004$ & $0.017 \pm 0.012$ \\
\midrule
\multirow{4}{*}{DINOv2 ViT-S, mean }
 & Before Adapter & Linear & $0.105 \pm 0.029$ & $0.052 \pm 0.008$ & $0.200 \pm 0.034$ \\
 & Before Adapter & MLP & $0.047 \pm 0.032$ & $0.022 \pm 0.008$ & $0.044 \pm 0.014$ \\
 & After Adapter & Linear & $0.059 \pm 0.020$ & $0.055 \pm 0.010$ & $0.123 \pm 0.008$ \\
 & After Adapter & MLP & $0.009 \pm 0.008$ & $0.006 \pm 0.002$ & $0.019 \pm 0.013$ \\
\midrule
\multirow{4}{*}{DINOv2 ViT-S, $2{\times}2$  grid}
 & Before Adapter & Linear & $0.028 \pm 0.018$ & $0.018 \pm 0.006$ & $0.065 \pm 0.009$ \\
 & Before Adapter & MLP & $0.025 \pm 0.024$ & $0.014 \pm 0.007$ & $0.031 \pm 0.013$ \\
 & After Adapter & Linear & $0.055 \pm 0.006$ & $0.083 \pm 0.011$ & $0.188 \pm 0.009$ \\
 & After Adapter & MLP & $0.004 \pm 0.004$ & $0.006 \pm 0.004$ & $0.021 \pm 0.013$ \\
\midrule
\multirow{4}{*}{VideoFlexTok, first register}
 & Before Adapter & Linear & $0.041 \pm 0.023$ & $0.033 \pm 0.009$ & $0.099 \pm 0.004$ \\
 & Before Adapter & MLP & $0.030 \pm 0.024$ & $0.031 \pm 0.022$ & $0.058 \pm 0.019$ \\
 & After Adapter & Linear & $0.062 \pm 0.020$ & $0.102 \pm 0.017$ & $0.304 \pm 0.020$ \\
 & After Adapter & MLP & $0.004 \pm 0.003$ & $0.012 \pm 0.007$ & $0.054 \pm 0.030$ \\
\midrule
\multirow{2}{*}{LeWM }
 & -- & Linear & $0.046 \pm 0.014$ & $0.029 \pm 0.015$ & $0.057 \pm 0.007$ \\
 & -- & MLP & $0.003 \pm 0.002$ & $0.005 \pm 0.005$ & $0.012 \pm 0.009$ \\
\bottomrule
\end{tabular}
\caption{\textbf{Pose-probe errors on Push-T.}
MSE ($\downarrow$) on standardized targets, mean $\pm$ std. 
\emph{Before Adapter}: encoder features before the adapter.
\emph{After Adapter}: planning states after the adapter, computed from the
same observations. LeWM is trained end to end, thus no adapter.}
\label{tab:probe_full_lewm}
\end{table*}

\subsection{State dimension}

A smaller planning state makes rollouts cheaper but may drop
information the planner needs. \Cref{tab:supp-capacity} varies the
state dimension on Push-T. The 192-dimensional default performs best;
64 and 384 dimensions are within about four points and still exceed
DINO-WM (73.5\%). Performance is therefore not sensitive to the exact
width, and a compact state suffices.

\subsection{Cube cost diagnostic}
\label{sec:supp-cube-diagnosis}

Section \ref{sec:cube-diagnosis} asks why planning on Cube is harder and separates two
explanations: the world model may predict the wrong outcome, or it may
predict correctly while the latent cost ignores what matters for the
task.

For each candidate action sequence, we compute two costs. The
\emph{predicted} cost is the latent distance to the goal at the end of
the model's rollout. The \emph{realized} cost executes the same
actions in the simulator, encodes the resulting image, and measures
its latent distance to the goal. A high Spearman correlation between
the two (Figure \ref{fig:cube-diagnosis}, left) means the model predicts outcomes well. We
then correlate the realized cost with the cube's distance to its goal
and with the gripper's distance to its goal (Figure \ref{fig:cube-diagnosis}, right). This
shows which object the latent cost actually tracks.

For the cube-aware cost in Table \ref{tab:cube-cost}, we fit a linear readout from each
model's fixed representation to the 3D cube position and plan with the
composite objective of \eqref{eq:cost-cube}, $\beta=0.3$. The world models are not
retrained. The readout needs cube-position labels only for fitting;
at test time it uses images alone. Because these labels come from the
simulator, we treat the result as a diagnostic, not as a reward-free
planner.

\end{document}